\documentclass[10pt,twocolumn,letterpaper]{article}
\usepackage{arxiv_twocol}

\usepackage{graphicx}
\usepackage{booktabs}
\usepackage{multirow}
\usepackage{algorithm}
\usepackage{algpseudocode}
\usepackage[most]{tcolorbox}
\usepackage[export]{adjustbox}
\usepackage{seqsplit}

\newcommand{\std}[1]{{\tiny $\pm$ #1}}

\hypersetup{
  pdftitle={BDRL: Budget-Aware Dual-Fidelity Reinforcement Learning for De Novo Drug Design},
  pdfauthor={Guozheng Sun, Xiuyuan Hu, Guoqing Liu, Chengbin Liang, Hao Zhang, Yimin Liu, Steve Liu}
}

\runningtitle{BDRL: Budget-Aware Dual-Fidelity Reinforcement Learning for \emph{De Novo} Drug Design}

\title{BDRL: Budget-Aware Dual-Fidelity Reinforcement Learning for \\ \emph{De Novo} Drug Design}

\author{%
  Guozheng Sun$^{1,*}$,
  Xiuyuan Hu$^{1,*}$,
  Guoqing Liu$^{2}$,
  Chengbin Liang$^{1}$,\\
  Hao Zhang$^{1,\dagger}$,
  Yimin Liu$^{1}$,
  Steve Liu$^{3}$
}

\affiliations{%
  $^{1}$Tsinghua University, Beijing, China \quad
  $^{2}$Microsoft Research AI for Science, Cambridge, United Kingdom\\
  $^{3}$MBZUAI, Abu Dhabi, United Arab Emirates
}

\emails{%
  \texttt{\{sgz25, huxy22, lcb25\}@mails.tsinghua.edu.cn},
  \texttt{guoqingliu@microsoft.com},\\
  \texttt{\{haozhang, yiminliu\}@tsinghua.edu.cn},
  \texttt{steve.liu@mbzuai.ac.ae}
}

\authornotes{%
  $^{*}$Both authors contributed equally to this research. \quad
  $^{\dagger}$Corresponding author.
}

\begin{document}

\maketitle
\thispagestyle{plain}

\begin{abstract}
\emph{De novo} drug design is a burgeoning frontier in AI for Science, where candidate molecules are typically optimized via computational predictions of protein--ligand binding affinities. A fundamental challenge in this domain is the inherent trade-off between the efficiency and accuracy of binding affinity scoring tools. While low-fidelity tools such as QuickVina-2 offer rapid but coarse estimates, high-fidelity tools like Boltz-2 provide superior precision at a substantially higher computational cost. Existing approaches usually employ single prediction fidelity, leading to either suboptimal optimization or inefficient resource usage. To address this, we propose \textbf{BDRL}, a \textbf{B}udget-Aware \textbf{D}ual-Fidelity \textbf{R}einforcement \textbf{L}earning framework for efficient and accurate molecular optimization. BDRL employs a molecule generator optimized with enhanced Group Relative Policy Optimization and introduces two agents to manage scoring resources. The Pro-Filter Agent selects promising molecules for low-cost Vina evaluation, while the Fideli-Refiner Agent selectively applies Boltz-2 re-scoring to pivotal samples, thereby correcting inaccuracies in low-fidelity evaluations.
Experiments show that BDRL achieves a superior balance between computational cost and scoring quality compared to single-fidelity baselines, enabling efficient and accurate drug design under budget constraints.
\end{abstract}

\section{Introduction}

\emph{De novo} drug design plays an important role in modern pharmacology and has recently emerged as a compelling application frontier for artificial intelligence in scientific discovery~\cite{deng2022artificial}. By autonomously generating novel molecular structures with desired biochemical properties, AI-driven approaches promise to substantially accelerate early-stage drug development and reduce reliance on costly trial-and-error wet-lab experiments~\cite{zhao2020advancing, wang2023scientific}. Among these approaches, reinforcement learning (RL) has become a dominant paradigm for molecular generation, as it enables direct optimization of molecular structures toward task-specific objectives~\cite{pereira2021diversity, wang2021multi}.

\begin{figure}[t]
  \centering
  \includegraphics[width=\linewidth]{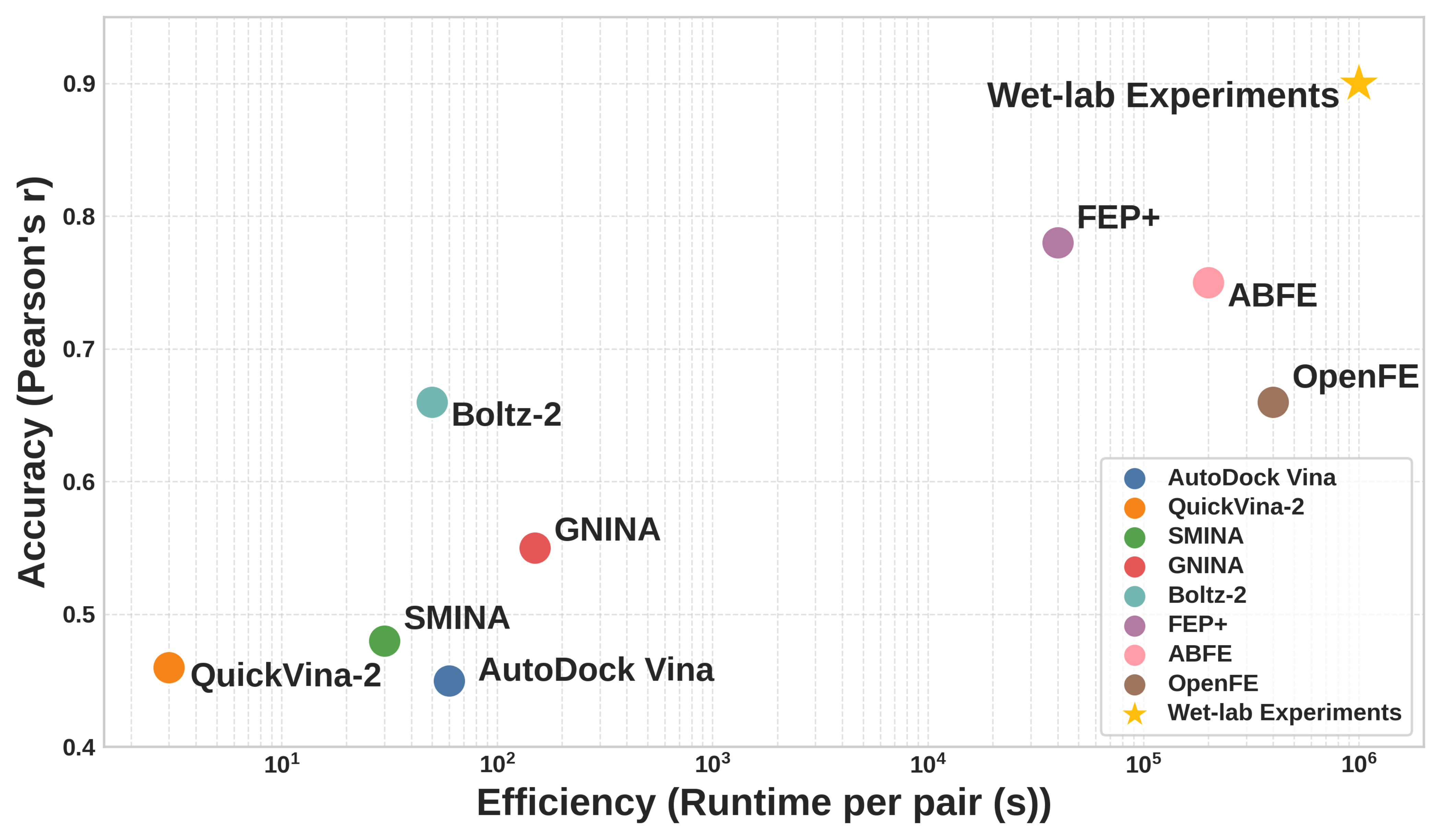}
  \caption{Comparison of the efficiency and accuracy across different binding affinity scoring tools.}
  \label{fig:accuracy_efficiency}
\end{figure}

A critical component of RL-based drug design is the accurate prediction of protein--ligand binding affinity, which serves as the reward signal guiding molecular optimization~\cite{huang2020deeppurpose, park2025mol}. The accuracy of the reward directly impacts the quality of the drug candidates discovered by the generative model~\cite{hu2025activity}. However, a fundamental challenge in practical \emph{de novo} drug design arises from the trade-off between prediction efficiency and accuracy~\cite{gao2023drugclip}.
As shown in Figure~\ref{fig:accuracy_efficiency}, fast scoring tools such as QuickVina-2 and SMINA enable high-throughput screening with modest computational costs, but their coarse-grained scoring functions often suffer from limited accuracy~\cite{trott2010autodock, alhossary2015fast, masters2020evaluation, mcnutt2021gnina}. In contrast, high-fidelity physics-based or learned scoring methods, such as Boltz-2 and FEP+, provide more reliable affinity predictions at the expense of substantially higher computational costs~\cite{passaro2025boltz2, wang2019protein, li2025fep, baumann2025large}. MFBind~\cite{eckmann2024mfbind} explores multi-fidelity affinity prediction, but mainly as a compound evaluation framework rather than a drug design method. As a result, naively applying high-fidelity scoring to all generated candidates is computationally prohibitive, while relying solely on low-fidelity scores risks misguiding the optimization process.

To address this challenge, we propose \textbf{BDRL}, a \textbf{B}udget-Aware \textbf{D}ual-Fidelity \textbf{R}einforcement \textbf{L}earning framework for efficient and accurate \emph{de novo} drug design under computational constraints. BDRL explicitly formulates binding affinity prediction as a dual-fidelity evaluation process and introduces two agents to strategically manage evaluation resources during policy optimization. By integrating molecular generation with adaptive reward refinement that selectively corrects low-fidelity predictions using high-fidelity re-scoring, BDRL enables accurate policy learning without a proportional increase in computational cost. Notably, BDRL does not aim to improve the intrinsic accuracy of affinity predictors, but instead treats the high-fidelity scorer as a fixed oracle and learns to allocate low- and high-fidelity evaluations to approach full high-fidelity optimization at a lower cost.

Specifically, BDRL uses a GPT-2 based molecule generator pre-trained on ChEMBL~\cite{mendez2019chembl} and fine-tunes it with an enhanced Group Relative Policy Optimization (GRPO) algorithm~\cite{guo2025deepseek}. To improve learning from sparse and noisy rewards, the enhanced GRPO incorporates a prioritized experience replay mechanism, enabling the policy to repeatedly learn from high-scoring molecules accumulated during training.
To further optimize computational resource allocation, BDRL introduces two LLM-based agents. The \textbf{Pro-Filter Agent} acts as an informed agent that leverages chemical knowledge to screen generated molecules and select promising candidates for low-cost Vina evaluation. By eliminating unpromising candidates early, the Pro-Filter significantly reduces unnecessary computations. High-scoring candidates are stored in the experience memory for experience replay. The \textbf{Fideli-Refiner Agent} then selectively applies expensive Boltz-2 re-scoring to pivotal samples drawn from the experience memory, using high-fidelity scores to calibrate noisy low-fidelity rewards and correct reward bias.
Experimental results demonstrate that BDRL achieves a substantially improved balance between computational efficiency and binding affinity accuracy compared to single-fidelity baselines.

The contributions of this work are summarized as follows:

\begin{itemize}
    \item
    We propose BDRL, a Budget-Aware Dual-Fidelity Reinforcement Learning framework for efficient and accurate \emph{de novo} drug design. Within BDRL, we introduce an enhanced GRPO algorithm to fine-tune a GPT-2--based molecule generator, enabling stable and efficient policy learning under sparse and dual-fidelity reward conditions.
    \item
    We propose the Pro-Filter Agent that performs intelligent pre-filtering of the generated molecules for low-cost Vina predictions, substantially reducing unnecessary computations while preserving high-potential candidates for downstream optimization.
    \item
    We propose the Fideli-Refiner Agent, which strategically assigns high-fidelity evaluations to pivotal samples from experience memory, dynamically recalibrating the reward landscape and mitigating convergence to inaccurate low-fidelity optima.
\end{itemize}

Experimental results show that BDRL attains performance comparable to full high-fidelity optimization while using less than 10\% of the computational cost. By prioritizing expensive evaluations only when they are most impactful, BDRL provides a principled and scalable paradigm for autonomous drug discovery under realistic computational budget constraints.

\begin{figure*}[t]
  \centering
  \includegraphics[width=\linewidth]{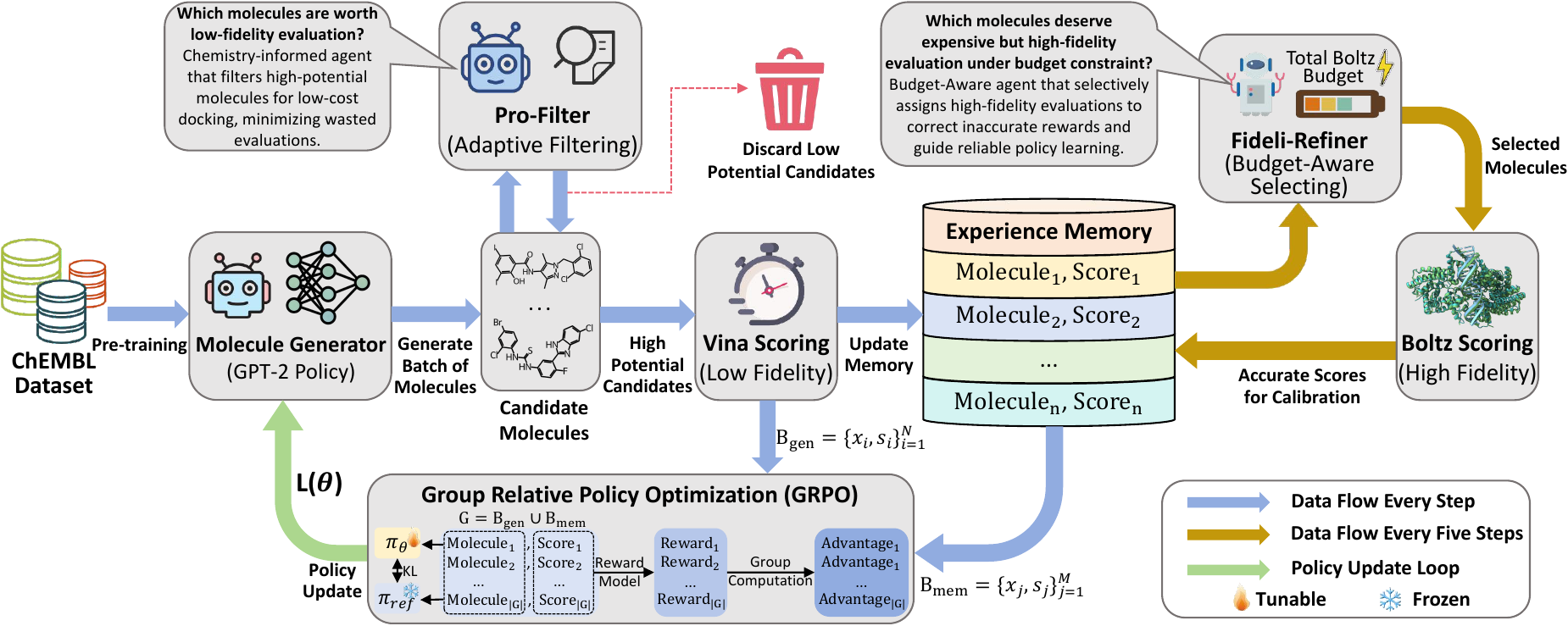}
  \caption{Overview of the BDRL framework. BDRL fine-tunes a ChEMBL-pretrained molecule generator with enhanced GRPO, while the Pro-Filter Agent selects promising molecules for low-cost Vina evaluation and the Fideli-Refiner Agent selectively performs high-fidelity Boltz-2 re-scoring to refine rewards.}
  \label{fig:main}
\end{figure*}

\section{Related Works}
\label{related_works}

\paragraph{Reinforcement learning for drug design.}
Recent advances in machine learning have accelerated \emph{de novo} drug design, with reinforcement learning becoming a widely used approach for optimizing molecule generators toward task-specific objectives~\cite{olivecrona2017molecular,staahl2019deep,blaschke2020memory}. To optimize molecular properties efficiently, early RL methods employed techniques such as vanilla policy gradient and Proximal Policy Optimization (PPO), alongside search-based refinement like Adaptive Monte Carlo Tree Search (AMCTS)~\cite{wang2023molecular, du2023flexible, zhang2023universal, ang2024novo, yadunandan2025react}. However, these methods can be unstable under sparse or biased rewards, especially when relying on low-fidelity scoring functions. Group-wise and ranking-based methods such as Group Relative Policy Optimization can improve robustness by optimizing policies according to relative performance within sample groups~\cite{guo2025deepseek}, making them suitable for molecular generation with highly variable rewards.

\paragraph{Binding affinity prediction tools.}
Binding affinity prediction tools provide essential feedback for molecular optimization, but they face a clear trade-off between efficiency and accuracy. As shown in Figure~\ref{fig:accuracy_efficiency}, fast docking tools such as AutoDock Vina~\cite{trott2010autodock}, QuickVina-2~\cite{alhossary2015fast}, and SMINA~\cite{masters2020evaluation} enable high-throughput screening but offer limited accuracy. Learning-based methods such as GNINA~\cite{mcnutt2021gnina} and Boltz-2~\cite{passaro2025boltz2} improve prediction quality at higher computational cost, while physics-based methods such as FEP+~\cite{wang2019protein}, ABFE~\cite{li2025fep}, and OpenFE~\cite{baumann2025large} are more accurate but orders of magnitude slower. While wet-lab experiments provide the gold standard, their million-second timescales render them impractical for iterative \emph{de novo} design. Therefore, applying high-fidelity scoring to all generated molecules is impractical, whereas relying only on low-fidelity tools may misguide molecular optimization. This motivates dual-fidelity strategies that selectively allocate expensive evaluations to promising candidates.

\paragraph{LLM Agents for Drug Design.}
LLM agents have been widely used in tasks requiring environment interaction, planning, and goal-directed decision-making~\cite{yao2022react,shinn2023reflexion,yao2023tree,xi2025rise}. By leveraging large language models to generate context-aware actions, they have shown strong potential in domains such as software engineering and dialogue systems. For example, code-oriented LLM agents can decompose programming tasks and generate executable code~\cite{chen2026rethinking}.
LLM agents have also shown promise in AI for Science, including multi-omics integration, retrosynthetic design, and hypothesis generation~\cite{liu2025retror,jin2024genegpt}. In the context of drug design, LLM agents have been employed to generate novel molecules with specific properties~\cite{m2024augmenting, liu2026drugtrail}. By leveraging their ability to learn from vast chemical datasets, these agents can generate syntactically valid molecular structures and optimize them for target properties like binding affinity and drug-likeness.

\section{Methodology}
\label{method}
This section presents the proposed BDRL framework, as illustrated in Figure~\ref{fig:main}. BDRL integrates dual-fidelity reward evaluation with reinforcement learning and agent-based resource allocation to enable efficient molecule optimization under computational budget constraints.

\subsection{Molecule Generator Pre-training and Policy Optimization Algorithm}

\paragraph{GPT-2 Molecule Generator Pre-training.}
We adopt a GPT-2 model as the molecule generator, which generates molecules as SMILES sequences token by token~\cite{du2022molgensurvey}. The generator is pre-trained on the ChEMBL dataset~\cite{mendez2019chembl} using unsupervised learning, allowing the model to capture the syntactic validity of SMILES sequences as well as common chemical motifs. This pre-training provides a chemically grounded initialization, which is later fine-tuned through reinforcement learning to optimize molecular generation toward specific protein targets.

\paragraph{Enhanced GRPO-based Policy Optimization.}
Building upon the initialization obtained from pre-training, the generator is then fine-tuned via enhanced GRPO to explicitly optimize target-specific binding affinity. At each training step, the current policy $\pi_\theta$ generates a batch of candidate molecules, which are first filtered by the Pro-Filter Agent to retain high-potential candidates $\{x_i\}$. The selected molecules are then evaluated by the QuickVina-2 scorer to obtain scores $\{s_i\}$. The resulting set
\begin{equation}
\text{B}_{\text{gen}} = \{x_i, s_i\}_{i=1}^{N}
\end{equation}
consists of the retained molecules and their corresponding scores.
To improve sample efficiency and stabilize training under sparse and noisy reward signals, we additionally perform experience replay by sampling a small set of $M$ molecules $\text{B}_{\text{mem}} = \{x_j, s_j\}_{j=1}^{M}$ from the experience memory that stores previously generated molecules ranked by their scores. The generated and replayed samples are merged into a single group
\begin{equation}
\text{G} = \text{B}_{\text{gen}} \cup \text{B}_{\text{mem}}=\{x_i, s_i\}_{i=1}^{|\text{G}|},
\end{equation}
which forms the optimization group for group-relative learning. Typically, these binding affinity scores are negative, with most values ranging approximately from $-5$ to $-15$ kcal/mol. To map these values to a bounded and well-behaved reward signal for policy optimization, we apply a reverse sigmoid transformation to the binding affinity score based on prior works~\cite{fu2021moler, hu2023novo}:
\begin{equation}
R_i = \frac{1}{1 + 10^{0.5(s_i + 10)}}.
\label{equ:reward}
\end{equation}

Instead of relying on absolute rewards, we compute advantages in a group-relative manner. For each molecule $x_i \in \text{G}$, the advantage is defined as
\begin{equation}
A_i = \frac{R_i - \text{mean}(\{R_1, R_2,\dots,R_{|\text{G}|}\})}{\text{std}(\{R_1, R_2,\dots,R_{|\text{G}|}\})},
\end{equation}
encouraging the policy to favor molecules that outperform their peers with respect to the protein target. This formulation effectively reduces variance and stabilizes learning under sparse and imperfect reward signals.
The generator is updated by maximizing the clipped GRPO objective with KL regularization:
\begin{equation}
\text{J}(\theta) = \text{J}_{\text{GRPO}}(\theta) - \beta \, \mathrm{D_{KL}}\big(\pi_\theta \,\|\, \pi_{\text{ref}}\big),
\end{equation}
where
\begin{equation}
\begin{aligned}
J_{\text{GRPO}}(\theta)
&= \frac{1}{|\text{G}|} \sum_{i=1}^{|\text{G}|}
\Big[
\min \big(
\rho_i(\theta) A_i, \\
&\qquad\qquad
\operatorname{clip}\big(\rho_i(\theta), 1-\epsilon, 1+\epsilon\big) A_i
\big)
\Big]
\end{aligned}
\end{equation}
and
\begin{equation}
\rho_i(\theta) = \frac{\pi_\theta(x_i)}{\pi_{\theta_{\text{old}}}(x_i)}.
\end{equation}

For replayed molecules $x_i \in \text{B}_{\mathrm{mem}}$, we recompute their action probabilities under $\pi_{\theta_{\text{old}}}$ to obtain an accurate ratio $\rho_i(\theta)$ for policy alignment. The KL term constrains the updated policy to stay close to the frozen pre-trained GPT-2 reference $\pi_{\text{ref}}$, with
\begin{equation}
\mathrm{D_{KL}}\big(\pi_\theta \,\|\, \pi_{\text{ref}}\big)
=
\frac{1}{|\text{G}|} \sum_{i=1}^{|\text{G}|}
\left[\log \frac{\pi_\theta(x_i)}{\pi_{\text{ref}}(x_i)}
\right].
\end{equation}

During each training step, $K$ policy update loops are performed on $\text{J}(\theta)$ with the previous policy $\pi_{\theta_{\text{old}}}$ held fixed, allowing the model to efficiently integrate feedback from both low-fidelity Vina scores and experience replay.
The overall training procedure is summarized in Algorithm~\ref{alg:algorithm1}.

\begin{algorithm}[t]
\caption{Enhanced GRPO-based Policy Optimization}
\label{alg:algorithm1}
\begin{algorithmic}[1]
\For{each training step}
    \State Generate candidate molecules with $\pi_\theta$
    \State Filter candidates using Pro-Filter to get set $\text{B}_{\text{gen}}$
    \State Evaluate $\text{B}_{\text{gen}}$ with QuickVina-2 scorer to obtain scores $\{s_i\}$
    \State Sample $M$ molecules from experience memory as $\text{B}_{\text{mem}}$
    \State Merge batches: $\text{G} \gets \text{B}_{\text{gen}} \cup \text{B}_{\text{mem}}$
    \State Transform scores $s_i$ into rewards $R_i$
    \State Compute group-relative advantages $A_i$
    \For{$k = 1$ to $K$}
        \State Compute the objective:
        \[\text{J}(\theta) = \text{J}_{\text{GRPO}}(\theta) - \beta \, \mathrm{D_{KL}}\big(\pi_\theta \,\|\, \pi_{\text{ref}}\big)\]
        \State Update policy: $\theta \gets \theta + \alpha \nabla_\theta \text{J}(\theta)$
    \EndFor
    \State Synchronize old policy: $\pi_{\theta_{\text{old}}} \gets \pi_\theta$
\EndFor
\end{algorithmic}
\end{algorithm}

\subsection{Pro-Filter for High-Potential Candidate Screening}

\begin{figure}[tbp]
  \centering
  \includegraphics[width=\linewidth]{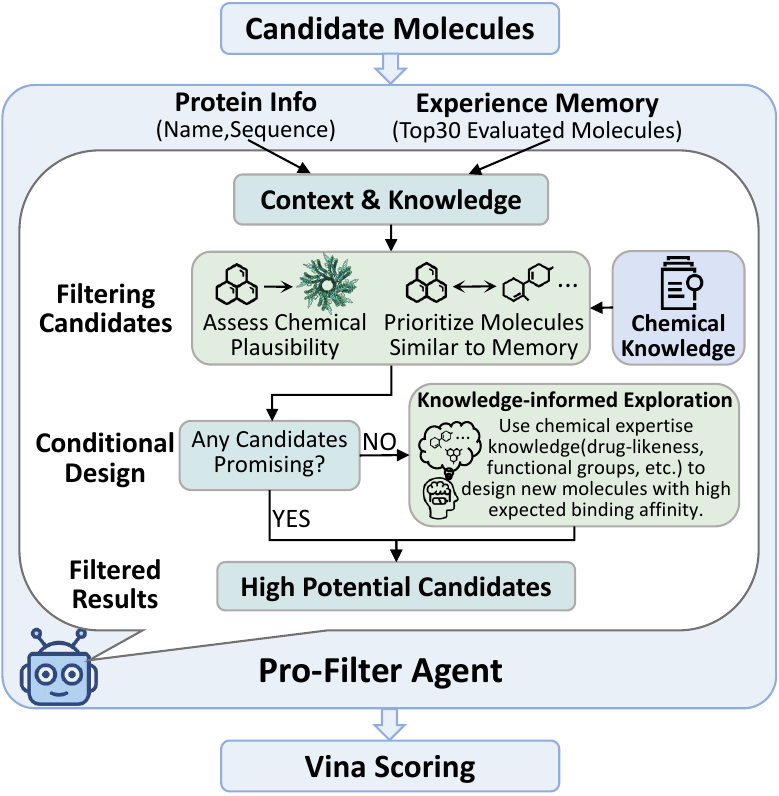}
  \caption{Mechanism of the Pro-Filter Agent.}
  \label{fig:pro_Filter}
\end{figure}

Despite the efficiency of QuickVina-2, evaluating a large batch of molecules generated by the policy $\pi_\theta$ during reinforcement learning remains computationally wasteful. In practice, a large fraction of raw samples produced by the generator are either chemically unreasonable or exhibit limited binding affinity. Assigning evaluations to such samples not only leads to unnecessary consumption of computational resources, but can also introduce noise into the reward signal.
Inspired by how human experts screen promising compounds based on chemical intuition before costly experimental assessments, we introduce Pro-Filter, an LLM-based agent that selects high-potential candidates before low-fidelity QuickVina-2 evaluation.

As shown in Figure~\ref{fig:pro_Filter}, given a batch of candidate SMILES generated by the current policy, the agent constructs a context \& knowledge by jointly leveraging target-specific information (protein name and sequence), and previously evaluated top-30 high-scoring molecules in the experience memory. Then, the Pro-Filter performs coarse screening by assessing chemical plausibility, including structural validity, drug-likeness, the presence of reasonable functional groups, and overall compatibility with the target protein based on general chemical prior knowledge. In addition, it prioritizes candidates that are structurally consistent with previously high-performing molecules stored in the memory. Candidates that are clearly unsuitable are discarded, while molecules that appear potentially promising are conservatively retained, even when their true affinity is uncertain.

If the number of selected promising candidates is insufficient, the agent performs knowledge-informed exploration by leveraging its chemical knowledge to generate additional candidate molecules with high expected binding potential. For these generated molecules, their action probabilities are computed under the current policy, ensuring that they can be consistently incorporated into the policy optimization objective. The generated molecules are then forwarded to the QuickVina-2 scorer for evaluation. By filtering and enriching candidate molecules prior to scoring, the Pro-Filter effectively concentrates computational resources on chemically meaningful and target-relevant regions of the search space. The prompt for the Pro-Filter Agent is provided in Appendix~\ref{appendix:pro_filter_details}.

\subsection{Fideli-Refiner for Budget-Aware Dynamic Reward Refinement}

\begin{figure}[tbp]
  \centering
  \includegraphics[width=\linewidth]{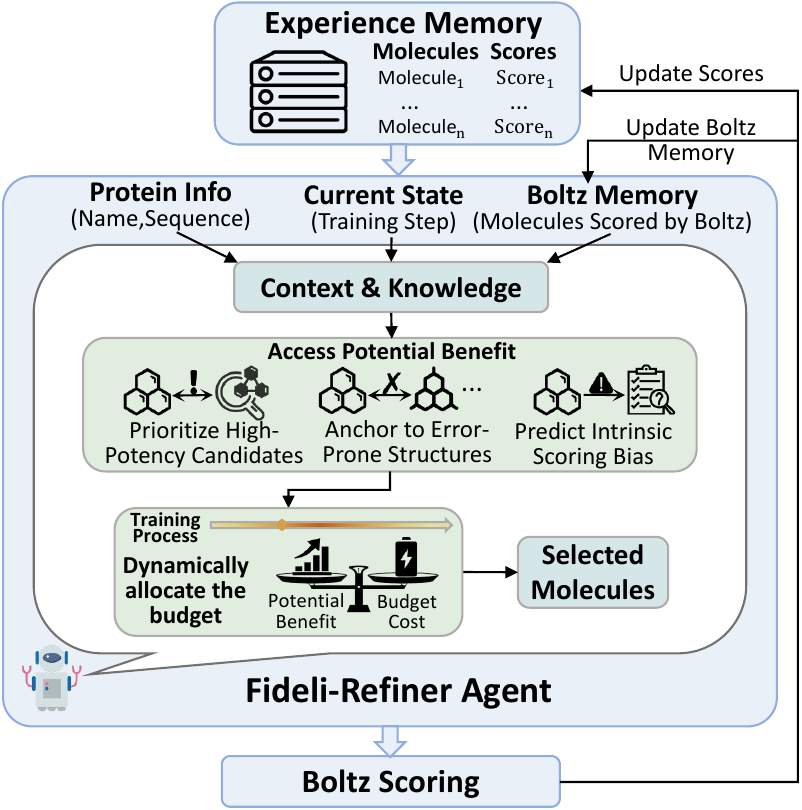}
  \caption{Mechanism of the Fideli-Refiner Agent.}
  \label{fig:Fideli_Refiner}
\end{figure}

While the Pro-Filter reduces unnecessary low-fidelity evaluations, relying solely on low-fidelity Vina scores can introduce bias that misguides policy learning. To address this limitation, we introduce the Fideli-Refiner, a strategic budget-aware agent that selectively allocates high-fidelity Boltz-2 evaluations to calibrate low-fidelity samples in the experience memory, ensuring accurate reward signals during training. The key idea is to treat Boltz-2 scoring as a scarce resource and apply it only to samples whose refinement is expected to be most beneficial for policy optimization.

As illustrated in Figure~\ref{fig:Fideli_Refiner}, given the experience memory containing candidate molecules and their corresponding low-fidelity scores, the Fideli-Refiner constructs a context \& knowledge by jointly leveraging the protein name and sequence, the current training step, and a Boltz memory. The Boltz memory records all molecules that have already been evaluated by the high-fidelity Boltz-2 scorer, together with the discrepancy between the corresponding low-fidelity and high-fidelity scores. This historical discrepancy information provides valuable guidance for identifying regions of the chemical space where low-fidelity scores are likely to be unreliable.
Based on this context, the Fideli-Refiner performs strategic, budget-aware selection by dynamically identifying a pivotal subset of molecules whose high-fidelity evaluation is expected to yield the greatest benefit under a constrained budget. The potential benefit of selecting a molecule is assessed from three complementary perspectives:
(i) prioritizing high-potency candidates by favoring molecules with high low-fidelity Vina scores, since inaccuracies in their rewards may exert a disproportionately large impact on policy learning;
(ii) anchoring to error-prone structures by selecting molecules structurally similar to candidates in the Boltz memory with large discrepancies between low- and high-fidelity scores, as such structural clusters often indicate a higher likelihood of scoring bias; and
(iii) predicting intrinsic scoring bias by leveraging the agent's chemical knowledge to identify molecules that are likely to suffer from low-fidelity scoring errors.

The selected molecules are re-scored by Boltz-2, and their high-fidelity affinities are used to update the corresponding entries in experience memory for subsequent replay. Newly evaluated molecules are also stored in Boltz memory to avoid redundant high-fidelity evaluations. The refinement process is performed every five training steps. At each refinement time, the Fideli-Refiner dynamically selects 3--10 molecules for Boltz-2 evaluation according to training progress and budget availability. It allocates fewer high-fidelity evaluations in the early stages when candidate quality is generally low and uncertainty is high, increases allocation as higher-quality molecules emerge, and reduces allocation near convergence when most high-scoring memory samples have already been evaluated by Boltz-2. In this way, the Fideli-Refiner injects sparse but accurate reward signals into training, improving policy refinement while controlling the high-fidelity evaluation budget. The prompt for the Fideli-Refiner Agent is provided in Appendix~\ref{appendix:Fideli-Refiner_details}.

\section{Experimental Results}
\label{experiments}
In this section, we present a comprehensive evaluation of the proposed BDRL framework. We first introduce the experimental setup, then compare BDRL with representative baselines on multiple protein targets, and finally conduct ablation studies to assess the contribution of each key component.

\begin{table*}[t]
\centering
\resizebox{\textwidth}{!}{
\setlength{\tabcolsep}{2.5pt}
\begin{tabular}{l ccc p{3pt} ccc p{3pt} ccc p{3pt} ccc p{3pt} ccc}
\toprule
\multirow{2}{*}{\textbf{Method}}
& \multicolumn{3}{c}{\textbf{6Y2F}} &&
  \multicolumn{3}{c}{\textbf{1SYH}} &&
  \multicolumn{3}{c}{\textbf{4LDE}} &&
  \multicolumn{3}{c}{\textbf{7JIR}} &&
  \multicolumn{3}{c}{\textbf{5R84}} \\
\cmidrule(lr){2-4}
\cmidrule(lr){6-8}
\cmidrule(lr){10-12}
\cmidrule(lr){14-16}
\cmidrule(lr){18-20}
& Top-10 & Top-100 & Hours &&
  Top-10 & Top-100 & Hours &&
  Top-10 & Top-100 & Hours &&
  Top-10 & Top-100 & Hours &&
  Top-10 & Top-100 & Hours \\
\midrule
MolRL-MGPT
& -10.041 & -8.969 & 25.9 &&
  -9.102 & -7.955 & 26.7 &&
  -9.361 & -8.557 & 29.9 &&
  -9.310 & -8.279 & 25.1 &&
  -8.702 & -7.916 & 23.8 \\

REINVENT
& -9.656 & -8.632 & 11.0 &&
  -8.464 & -7.355 & 10.8 &&
  -8.713 & -7.950 & 11.5 &&
  -8.906 & -7.853 & 11.2 &&
  -8.377 & -7.459 & 10.6 \\

ChemRLformer
& -9.380 & -8.426 & 16.2 &&
  -8.893 & -7.728 & 15.4 &&
  -9.248 & -8.405 & 17.5 &&
  -9.138 & -8.246 & 15.6 &&
  -8.314 & -7.480 & 15.4 \\

Mol-AIR
& -9.786 & -8.724 & 14.4 &&
  -8.737 & -7.594 & 14.3 &&
  -9.045 & -8.311 & 16.0 &&
  -9.075 & -8.144 & 14.1 &&
  -8.527 & -7.743 & 14.6 \\
\midrule
BDRL-Vina
& -9.914 & -8.810 & 12.7 &&
  -9.229 & -8.001 & 12.7 &&
  -9.539 & -8.639 & 13.8 &&
  -9.395 & -8.450 & 13.1 &&
  -8.878 & -7.972 & 12.9 \\

BDRL-Boltz (Budgeted)
& -9.632 & -8.730 & 26.0 &&
  -9.917 & -9.292 & 30.0 &&
  -10.710 & -9.597 & 47.0 &&
  -9.615 & -8.836 & 27.0 &&
  -9.442 & -8.737 & 26.0 \\

BDRL-Boltz (Unlimited)
& -12.831 & -12.508 & 360.9 &&
  -11.481 & -11.163 & 457.3 &&
  -12.626 & -12.284 & 1031.0 &&
  -10.722 & -10.213 & 405.3 &&
  -11.128 & -10.420 & 384.4 \\
\midrule
BDRL
& -12.303 & -11.969 & 26.9 &&
  -11.269 & -10.737 & 29.7 &&
  -12.151 & -11.746 & 46.3 &&
  -10.603 & -10.106 & 26.5 &&
  -10.863 & -10.168 & 25.8 \\
\bottomrule
\end{tabular}
}
\caption{Performance comparison of BDRL and baseline methods on five representative protein targets.}
\label{tab:main_results}
\end{table*}

\subsection{Experimental Setup}
\paragraph{Implementation Details.}
We adopt SMILES representations for scalable molecular generation~\cite{du2022molgensurvey}. The GPT-2 molecule generator is configured with 12 transformer layers, 12 attention heads per layer, and an embedding size of 384, resulting in a total of 21.38 million parameters. Details about the ChEMBL dataset for pre-training are provided in Appendix~\ref{appendix:dataset}. During GRPO fine-tuning, the KL regularization coefficient $\beta$ is set to 0.001, and the clipping coefficient $\epsilon$ is 0.2. We adopt a learning rate of $\alpha=2\times10^{-5}$ and perform $K=2$ policy updates per step to stabilize optimization, and the training process is carried out over 500 steps. The generator samples 128 candidate molecules per training step, from which the Pro-Filter conservatively selects 64 high-potential molecules ($N$) for downstream evaluation. In addition, 5 molecules ($M$) are randomly sampled from the top 25 highest-scoring molecules in experience memory for experience replay. We use the ChatGPT-4o API as the language model backend for the agent components with the temperature set to 0.2. All experiments are conducted on NVIDIA A100 GPUs, and wall-clock time is recorded to assess computational efficiency.

\paragraph{Baselines.}
We evaluate our method against several representative baselines: including MolRL-MGPT~\cite{hu2023novo}, REINVENT~\cite{loeffler2024reinvent}, ChemRLformer~\cite{ghugare2024searching}, and Mol-AIR~\cite{park2025mol}, which represent state-of-the-art reinforcement learning--based \emph{de novo} drug design approaches.

To ensure a more comprehensive and fair comparison, we additionally include multiple variants of our method evaluated under different scoring strategies and computational budget settings.
Specifically, \textbf{BDRL-Vina} only uses QuickVina-2 for binding affinity prediction, completely excluding high-fidelity Boltz-2 re-scoring, while maintaining the same number of training steps as BDRL.
\textbf{BDRL-Boltz (Budgeted)} relies exclusively on Boltz-2 scoring for all generated molecules under the same evaluation budget constraint as BDRL.
Finally, \textbf{BDRL-Boltz (Unlimited)} removes the budget constraint and applies Boltz-2 scoring to all generated molecules using the same training steps as BDRL, representing the upper-bound performance.

\paragraph{Metrics.}
To evaluate the performance of different methods, we conduct experiments on five representative protein targets. Three of them are selected from the TARTARUS benchmark~\cite{nigam2023tartarus}, namely 6Y2F, 1SYH, and 4LDE. The other two targets, 7JIR and 5R84~\cite{rogers2023sars}, correspond to the main protease of SARS-CoV-2. Details of the protein targets are provided in Appendix~\ref{appendix:benchmark}. It should be noted that this work does not aim to improve the predictive accuracy of existing scoring tools. Instead, it investigates how to integrate low- and high-fidelity evaluations to achieve performance close to that of using high-fidelity evaluations alone, while substantially reducing computational cost. Accordingly, we assess the generated molecules using high-fidelity binding affinities computed by Boltz-2, and report the mean binding affinities of the top-10 and top-100 molecules for each target. In addition, we report the total computational cost in terms of NVIDIA A100 GPU-hours to evaluate the computational efficiency of different methods. For all three metrics, lower values indicate better performance. Notably, the inference time of API calls is also included in the total time measurement. We further provide the token usage of API calls in Appendix~\ref{appendix:agents}. All results are averaged over three independent runs.

\subsection{Performance Comparison of Different Methods}

As shown in Table~\ref{tab:main_results}, BDRL outperforms all compared methods in both Top-10 and Top-100 mean binding affinities across all five protein targets. For instance, on the 6Y2F target, BDRL achieves a Top-10 binding affinity of $-12.303$, significantly better than MolRL-MGPT ($-10.041$) and Mol-AIR ($-9.786$). The performance of BDRL variants highlights the importance of reward calibration. BDRL-Vina and BDRL-Boltz (Budgeted) yield lower performance compared to the full BDRL framework, with BDRL-Vina achieving a Top-10 binding affinity of $-9.914$ and BDRL-Boltz (Budgeted) achieving $-9.632$, indicating that relying solely on low-fidelity Vina scores or a constrained high-fidelity budget can lead to biased or insufficient optimization. Despite the higher theoretical performance of BDRL-Boltz (Unlimited), which requires 360.9 hours to achieve a Top-10 binding affinity of $-12.831$, BDRL achieves nearly identical results using less than 10\% of the computational resources. This demonstrates the effectiveness of the dual-fidelity framework in dynamically refining reward signals and enabling efficient optimization, allowing BDRL to achieve near-optimal performance at a fraction of the computational cost. We further evaluate BDRL with different LLM backends, and the results in Appendix~\ref{appendix:apis} show only minor variations, suggesting that BDRL is robust to the choice of LLM backend rather than being tied to a specific API.

\subsection{Ablation Study}

\begin{table*}[t]
\centering
\resizebox{\textwidth}{!}{
\setlength{\tabcolsep}{2.5pt}
\begin{tabular}{l ccc p{3pt} ccc p{3pt} ccc p{3pt} ccc p{3pt} ccc}
\toprule
\multirow{2}{*}{\textbf{Method}}
& \multicolumn{3}{c}{\textbf{6Y2F}} &&
  \multicolumn{3}{c}{\textbf{1SYH}} &&
  \multicolumn{3}{c}{\textbf{4LDE}} &&
  \multicolumn{3}{c}{\textbf{7JIR}} &&
  \multicolumn{3}{c}{\textbf{5R84}} \\
\cmidrule(lr){2-4}
\cmidrule(lr){6-8}
\cmidrule(lr){10-12}
\cmidrule(lr){14-16}
\cmidrule(lr){18-20}
& Top-10 & Top-100 & Hours &&
  Top-10 & Top-100 & Hours &&
  Top-10 & Top-100 & Hours &&
  Top-10 & Top-100 & Hours &&
  Top-10 & Top-100 & Hours \\
\midrule
BDRL (Full)
& -12.303 & -11.969 & 26.9 &&
  -11.269 & -10.737 & 29.7 &&
  -12.151 & -11.746 & 46.3 &&
  -10.603 & -10.106 & 26.5 &&
  -10.863 & -10.168 & 25.8 \\

BDRL w/o GRPO
& -11.776 & -11.495 & 25.4 &&
  -10.934 & -10.417 & 29.1 &&
  -11.783 & -11.394 & 45.8 &&
  -10.210 & -9.763 & 26.0 &&
  -10.417 & -9.736 & 25.5 \\

BDRL w/o Pro-Filter
& -11.531 & -11.282 & 24.6 &&
  -10.675 & -10.158 & 28.2 &&
  -11.498 & -11.109 & 44.9 &&
  -10.037 & -9.580 & 24.4 &&
  -10.285 & -9.640 & 24.0 \\

BDRL w/o Fideli-Refiner
& -11.768 & -11.477 & 24.7 &&
  -10.823 & -10.371 & 29.3 &&
  -11.661 & -11.307 & 44.0 &&
  -10.139 & -9.697 & 24.1 &&
  -10.372 & -9.683 & 24.2 \\
\bottomrule
\end{tabular}
}
\caption{Ablation study of BDRL components.}
\label{tab:ablation_results}
\end{table*}

To demonstrate the contribution of each component in BDRL, we conduct three ablation experiments. In BDRL w/o GRPO, we replace the GRPO module with a standard policy gradient method. In BDRL w/o Pro-Filter, we remove the Pro-Filter agent and use an SA-based filter to select 64 molecules from the candidate SMILES generated at each training step, applying the synthetic accessibility core as a simple attribute filter. In BDRL w/o Fideli-Refiner, we replace the agent's selection strategy with score-based selection, which selects the highest-scoring molecules from the experience memory while ensuring they have not been re-scored by Boltz-2.

As shown in Table~\ref{tab:ablation_results}, removing GRPO leads to a decrease in binding performance, with the average Top-10 and Top-100 binding affinities dropping by approximately 0.41 and 0.38, respectively. This demonstrates that GRPO is crucial for stabilizing and improving policy optimization. Excluding the Pro-Filter causes a more significant performance degradation, with Top-10 and Top-100 affinities dropping by about 0.63 and 0.59, respectively. This underscores the importance of prioritizing high-potential candidates during training. Similarly, replacing the Fideli-Refiner causes a decrease of approximately 0.49 in the Top-10 affinity and 0.44 in the Top-100 affinity. Notably, while removing individual components leads to performance reductions, the computational time remains relatively stable across all variants. Overall, these results highlight that all components contribute meaningfully to BDRL's effectiveness, with the full framework achieving the best results across all protein targets.

\subsection{Analysis of the Agents}

\begin{figure}[tbp]
  \centering
  \includegraphics[width=\linewidth]{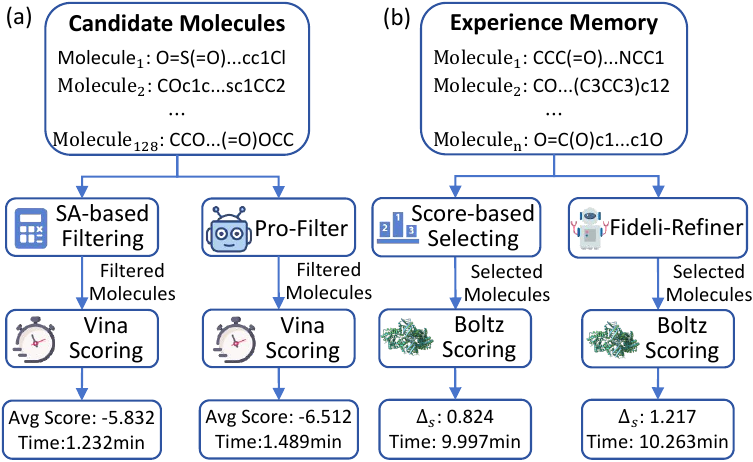}
  \caption{Qualitative analysis of the agents.}
  \label{fig:ablation}
\end{figure}

\paragraph{Quantitative Performance Analysis.}
To further validate the role of the agents, we conduct a focused quantitative analysis on the 6Y2F target to provide a more detailed examination of the Pro-Filter and Fideli-Refiner Agents. Specifically, we examine model behavior and time consumption at the 100th training step under controlled settings, with and without each component.

Figure~\ref{fig:ablation}(a) compares the average QuickVina scores obtained with and without the Pro-Filter Agent. When using the Pro-Filter, the average Vina score is $-6.512$, with a time consumption of 1.489 minutes. In contrast, when molecules are filtered based on the SA score, the average score drops to $-5.832$, and the time required is slightly reduced to 1.232 minutes. This demonstrates that the Pro-Filter can effectively filter higher-quality candidate molecules with only a slight increase in time.

Figure~\ref{fig:ablation}(b) analyzes the impact of the Fideli-Refiner Agent by reporting the cross-fidelity discrepancy between Boltz-2 and Vina scores using Fideli-Refiner selection and score-based selection. We define this discrepancy as the absolute difference between the Boltz-2 and QuickVina scores for selected molecules, given by:
\begin{equation}
\Delta_s = \mathbb{E}_{x \in \mathcal{S}} \big[\, \lvert s_{\text{Boltz}}(x) - s_{\text{Vina}}(x) \rvert \,\big],
\end{equation}
where $s_{\text{Boltz}}(\cdot)$ and $s_{\text{Vina}}(\cdot)$ are the Boltz-2 and QuickVina scoring methods, respectively, and $\mathcal{S}$ is the set of molecules selected for high-fidelity re-scoring. With the Fideli-Refiner enabled, the discrepancy $\Delta_s$ is 1.217, with a time consumption of 10.263 minutes. Without the Fideli-Refiner, $\Delta_s$ is reduced to 0.824, and the time consumption is slightly lower at 9.997 minutes. These results indicate that the Fideli-Refiner effectively identifies molecules for which low-fidelity scores are most likely unreliable, thus refining the reward signals and contributing to more accurate policy optimization.

\begin{figure}[tbp]
  \centering
  \includegraphics[width=\linewidth]{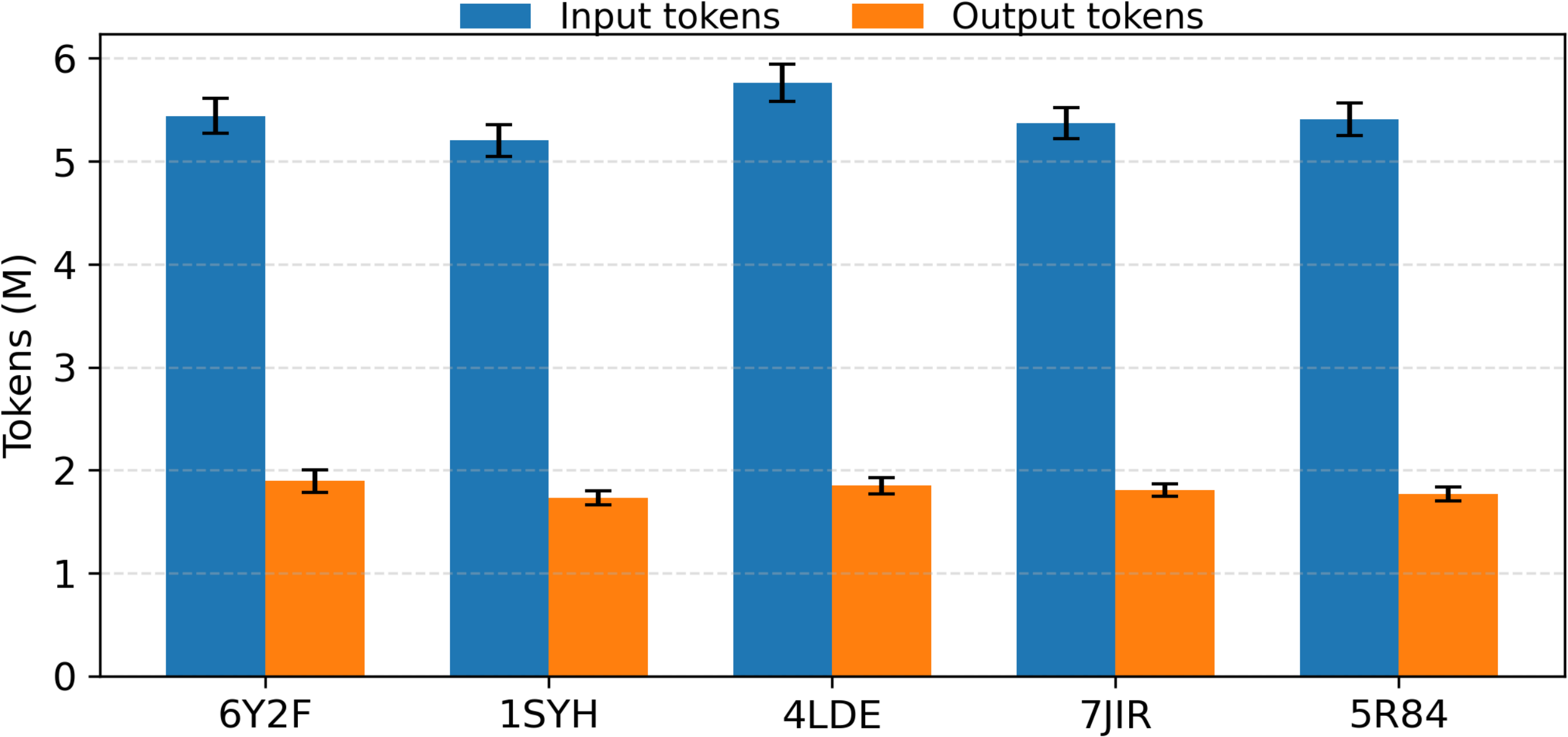}
  \caption{Total token usage of the agents across various proteins during optimization.}
  \label{fig:all_token}
\end{figure}

\paragraph{Token Usage Analysis.}
To further evaluate the practical overhead introduced by LLM agents, we report the token usage of API calls during optimization. As shown in Figure~\ref{fig:all_token}, training on a single protein typically requires approximately 5.5M input tokens and 1.8M output tokens, indicating a relatively modest token cost. More importantly, the cost of these API calls is substantially lower than the GPU cost saved by reducing expensive high-fidelity evaluations. Therefore, the proposed dual-fidelity framework not only improves optimization efficiency but also provides clear economic benefits in practical deployment, making it a cost-effective and efficient framework for molecular optimization.

\section{Conclusion}
\label{conclusion}
In this work, we propose BDRL, a Budget-Aware Dual-Fidelity Reinforcement Learning framework for efficient \emph{de novo} drug design. By combining enhanced GRPO-based policy optimization with two LLM-driven agents, BDRL adaptively allocates low- and high-fidelity evaluations to improve binding affinity prediction under limited computational budgets. Experiments on multiple protein targets show that BDRL achieves near-optimal binding affinity with substantially reduced computational cost, consistently outperforming single-fidelity baselines. These results demonstrate the effectiveness of dual-fidelity feedback for reinforcement learning--driven molecular generation and highlight BDRL as a scalable and cost-efficient framework for practical drug discovery.
Future work will extend BDRL to multi-objective molecular optimization, aiming to jointly improve binding affinity, drug-like properties, and structural diversity.

\bibliographystyle{unsrtnat}
\bibliography{references}

\clearpage
\appendix

\section{Details of the Agents}
\label{appendix:agents}

\subsection{The Pro-Filter Agent}
\label{appendix:pro_filter_details}

\noindent The following prompt is used to guide the Pro-Filter Agent:

\begin{tcolorbox}[colback=blue!3!white,colframe=arxivblue,title=Pro-Filter Prompt, sharp corners, breakable, fontupper=\small]
\textbf{Role:}

You are an expert in molecular docking and drug discovery. Your task is to act as a Pro-Filter, a sophisticated screening agent designed to filter, prioritize, and enrich candidate molecules with high binding potential to the target protein \texttt{\{Protein\_Name\}} with the amino acid sequence: \texttt{\{Protein\_Sequence\}}.

\textbf{Task:}

Your objective is to identify the most promising \texttt{\{Count\}} molecules in candidate SMILES \texttt{\{Candidate\_SMILES\}} based on the following criteria.

\textbf{Criteria:}

    -- \textbf{Chemical Plausibility}: Ensure that the molecules are chemically valid, structurally sound, and exhibit drug-like properties.

    -- \textbf{Target Compatibility}: Use your chemical knowledge to assess the compatibility of the molecules with the target protein. Consider binding energy, molecular scaffold, functional groups, stereochemistry, topology, potential interactions, and other properties with the active site of the protein.

    -- \textbf{Prioritize Molecules Similar to Memory}: Prioritize candidates that are structurally consistent with the top-30 high-scoring molecules stored in the memory \texttt{\{Memory\_Top30\}}. It is a reference set of validated high-affinity ligands. In addition, you should avoid selecting any SMILES already present in this memory to maintain chemical diversity. Leverage structural similarity and known binding patterns to guide your selection.

    -- \textbf{Knowledge-Informed Exploration}: If the number of selected promising candidates is insufficient, leverage your chemical expertise (drug-likeness, functional groups, etc.) and the prior high-scoring molecules in the top-30 memory to generate additional candidates with higher binding potential.

    -- \textbf{Filtering Count}: Filter exactly \texttt{\{Count\}} molecules that best meet the above criteria. Ensure the output strictly adheres to this number.

\textbf{Output:}

Provide your output strictly as a JSON array of SMILES strings, with no explanations or additional text.
\end{tcolorbox}

\begin{figure}[htbp]
  \centering
  \includegraphics[width=\linewidth]{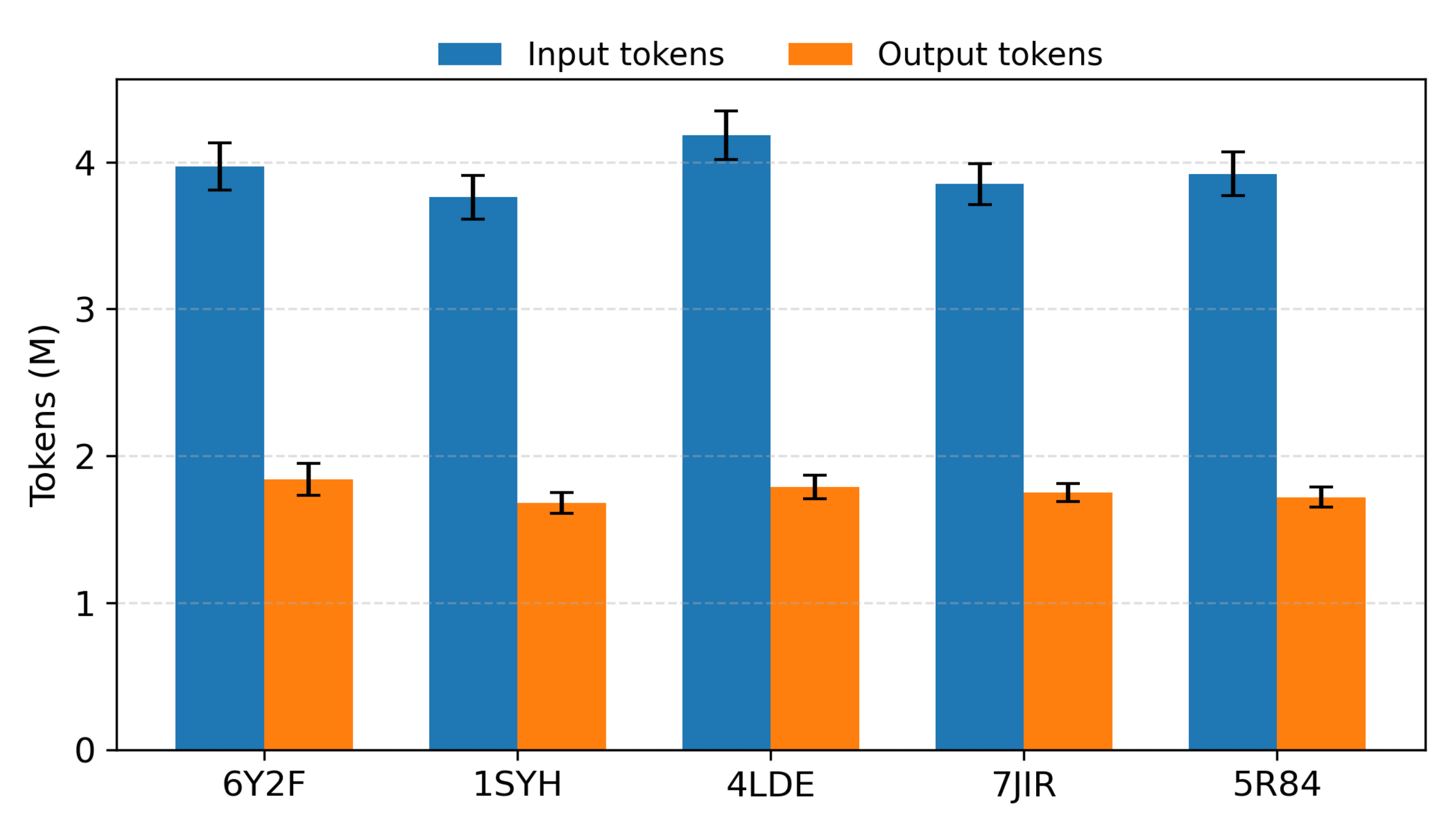}
  \caption{The Pro-Filter token usage across various proteins.}
  \label{fig:pro_filter_token}
\end{figure}

To assess the token consumption of the Pro-Filter agent, we report the token usage incurred by BDRL throughout the full training process across different proteins, as illustrated in Figure~\ref{fig:pro_filter_token}. As shown in the figure, training on a single protein typically requires approximately 4M input tokens and 1.8M output tokens, indicating a relatively modest token cost.

\subsection{The Fideli-Refiner Agent}
\label{appendix:Fideli-Refiner_details}

\noindent The following prompt is used to guide the Fideli-Refiner Agent:

\begin{tcolorbox}[colback=blue!3!white,colframe=arxivblue,title=Fideli-Refiner Prompt, sharp corners, breakable, fontupper=\small]
\textbf{Role:}

You are an expert in molecular docking and drug discovery. Your task is to act as a Fideli-Refiner, an advanced agent designed to selectively allocate high-fidelity evaluations to candidate molecules with potentially inaccurate low-fidelity binding affinities to the target protein \texttt{\{Protein\_Name\}} with the amino acid sequence: \texttt{\{Protein\_Sequence\}}.

\textbf{Task:}

Your objective is to prioritize and identify the most inaccurate molecules requiring re-evaluation. Select a minimum of 3 and a maximum of 10 molecules for re-scoring.

\textbf{Context:}

- Candidate SMILES strings are \texttt{\{Experience\_Memory\}}, each with an associated low-fidelity score.

- Boltz memory \texttt{\{Boltz\_Memory\}} includes previously evaluated molecules and their high-fidelity scores.

- Training Progress: Total training consists of \texttt{\{Total\_Steps\}} steps. Currently, training is at step \texttt{\{Step\}}. Determine the number of molecules to re-score based on the current training stage:

    -- Early stages (e.g., steps 0-100): Allocate fewer evaluations due to high uncertainty and lower-quality candidates.

    -- Mid stages (e.g., steps 100-400): Gradually increase evaluations as higher-quality candidates emerge.

    -- Final stages (e.g., steps 400-500): Reduce evaluations as most high-quality molecules have been evaluated.

Once the number of molecules to re-score has been determined, you should prioritize the selection based on the following criteria.

\textbf{Criteria:}

    -- \textbf{High-Potency Candidates}: Prioritize molecules with high raw low-fidelity Vina scores, as inaccuracies in these top-tier candidates can disproportionately mislead the policy gradient and lead to suboptimal convergence.

    -- \textbf{Error-Prone Structures}: Select molecules that are structurally similar to candidates in the Boltz memory exhibiting large discrepancies between low-fidelity and high-fidelity scores, as such clusters suggest a higher likelihood of scoring bias.

    -- \textbf{Intrinsic Scoring Bias}: Utilize your chemical knowledge (binding energy, molecular scaffold, functional groups, etc.) to identify molecules likely to suffer from low-fidelity scoring errors based on their molecular structure and context.

\textbf{Output:}

Provide your output strictly as a JSON array of SMILES strings, with no explanations or additional text.
\end{tcolorbox}

\begin{figure}[htbp]
  \centering
  \includegraphics[width=\linewidth]{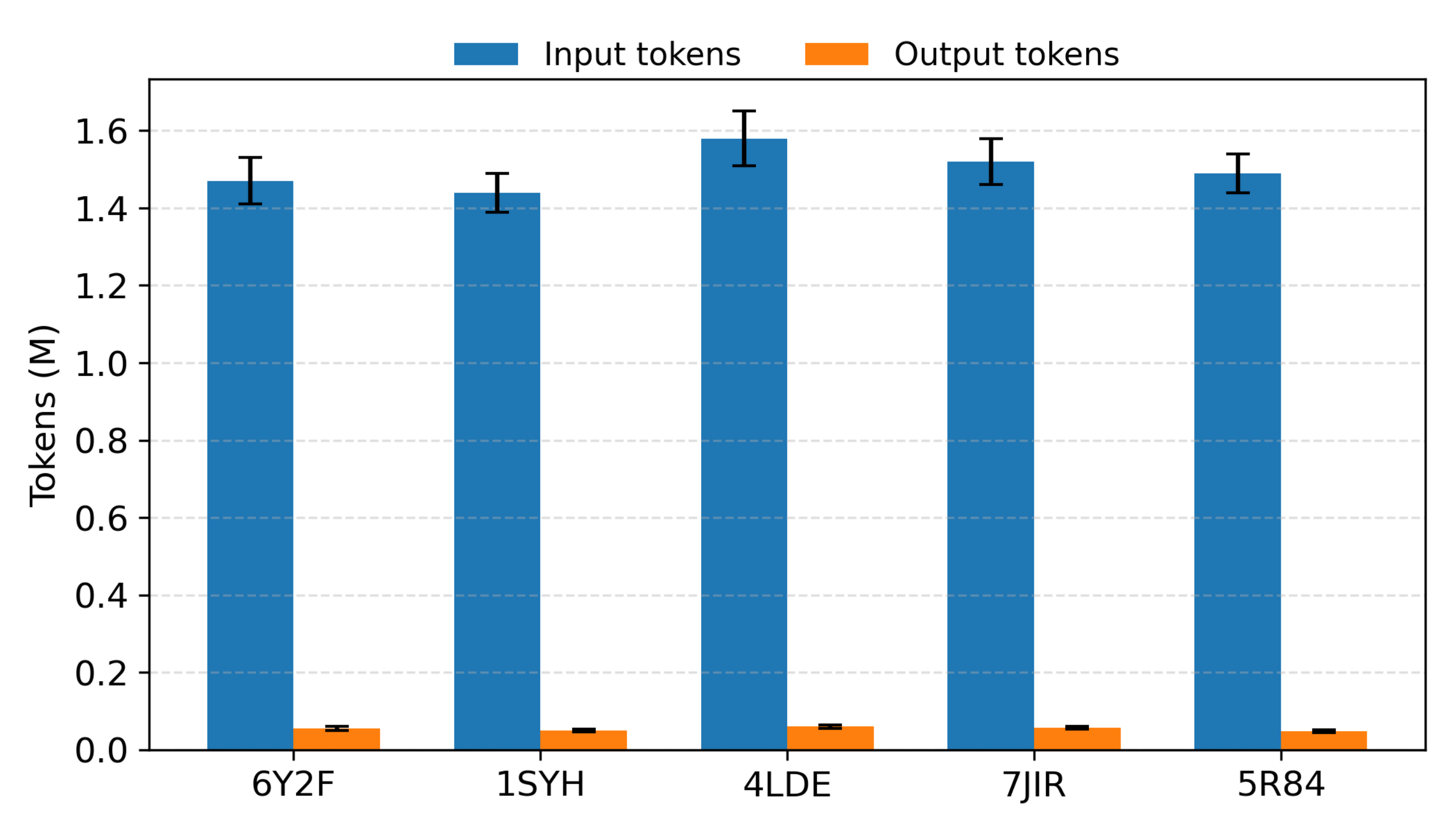}
  \caption{The Fideli-Refiner token usage across various proteins.}
  \label{fig:Fideli-Refiner_token}
\end{figure}

To quantify the token overhead introduced by the Fideli-Refiner agent, we summarize the token usage of BDRL over the complete training pipeline for various proteins, as shown in Figure~\ref{fig:Fideli-Refiner_token}. The results indicate that training on a single protein consumes roughly 1.5M input tokens and 0.05M output tokens, reflecting a minimal token cost.

\section{Details of ChEMBL and Protein Targets}
\label{appendix:datasetandbenchmark}

\subsection{ChEMBL Dataset}
\label{appendix:dataset}

\begin{figure}[htbp]
  \centering
  \includegraphics[width=\linewidth]{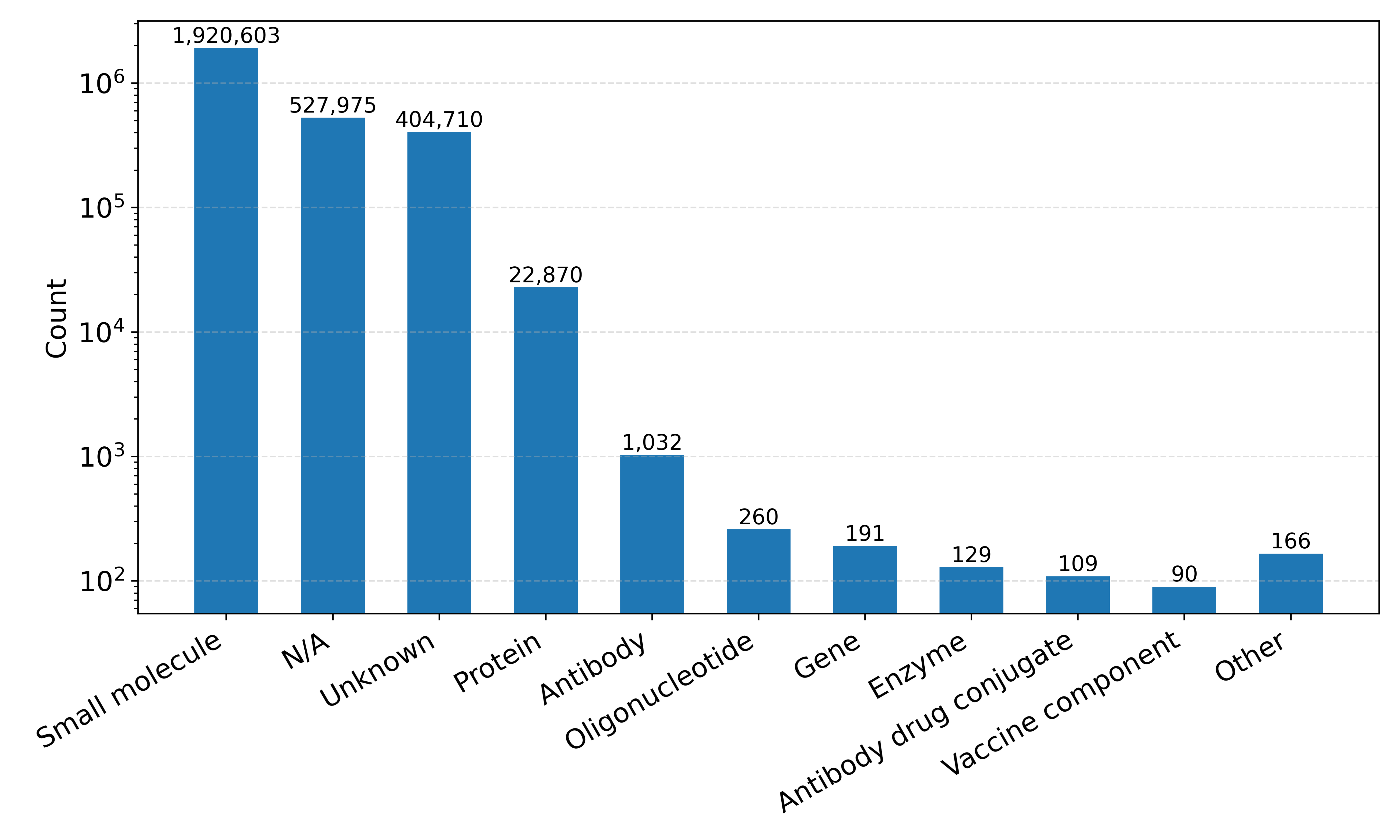}
  \caption{The distribution of the compounds in ChEMBL.}
  \label{fig:dataset}
\end{figure}

ChEMBL is a manually curated database of bioactive molecules with drug-like properties. It integrates chemical, bioactivity, and genomic information to facilitate the translation of genomic insights into effective therapeutics. In this work, we use the compound subset of ChEMBL to pre-train our GPT-2--based molecule generator. The distribution of compounds is shown in Figure~\ref{fig:dataset}, and we select roughly 2 million small molecules for pre-training. The pre-training process takes approximately 5 hours on a single NVIDIA A100 GPU.

\subsection{Introduction of the Protein Targets}
\label{appendix:benchmark}

The targets 6Y2F, 1SYH, and 4LDE are selected from the TARTARUS benchmark, a modular benchmark suite designed for realistic inverse molecular design. TARTARUS aims to bridge the gap between simplified benchmarks and real-world applications in materials, drug, and reaction design. The targets 7JIR and 5R84 are drawn from the SARS-CoV-2 billion-compound docking study, providing additional challenging protein targets related to antiviral drug discovery. Together, these five targets cover diverse disease-related scenarios and different structural characteristics, thereby enabling a comprehensive evaluation of the proposed framework across heterogeneous drug design settings.

\begin{figure}[tbp]
  \centering
  \includegraphics[width=\linewidth]{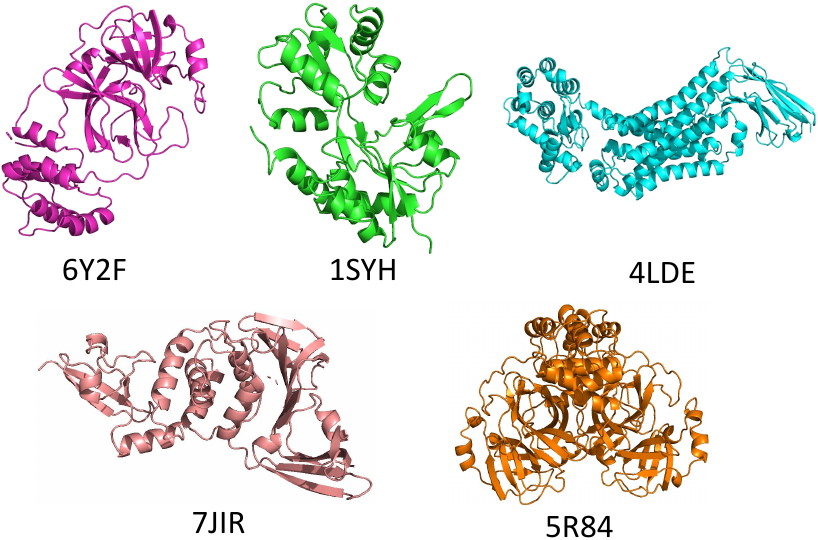}
  \caption{3D visualization of the protein targets.}
  \label{fig:proteins}
\end{figure}

\begin{table*}[t]
\centering
\resizebox{\textwidth}{!}{
\setlength{\tabcolsep}{2.0pt}
\begin{tabular}{l ccc ccc ccc ccc ccc}
\toprule
\multirow{2}{*}{\textbf{LLM Backend}}
& \multicolumn{3}{c}{\textbf{6Y2F}}
& \multicolumn{3}{c}{\textbf{1SYH}}
& \multicolumn{3}{c}{\textbf{4LDE}}
& \multicolumn{3}{c}{\textbf{7JIR}}
& \multicolumn{3}{c}{\textbf{5R84}} \\
\cmidrule(lr){2-4}
\cmidrule(lr){5-7}
\cmidrule(lr){8-10}
\cmidrule(lr){11-13}
\cmidrule(lr){14-16}
& Top-10 & Top-100 & Hours
& Top-10 & Top-100 & Hours
& Top-10 & Top-100 & Hours
& Top-10 & Top-100 & Hours
& Top-10 & Top-100 & Hours \\
\midrule
GPT-4o
& -12.303 & -11.969 & 26.9
& -11.269 & -10.737 & 29.7
& -12.151 & -11.746 & 46.3
& -10.603 & -10.106 & 26.5
& -10.863 & -10.168 & 25.8 \\
GPT-5.1
& -12.397 & -12.013 & 26.6
& -11.326 & -10.711 & 29.5
& -12.267 & -11.853 & 46.2
& -10.589 & -10.087 & 26.8
& -10.860 & -10.214 & 26.2 \\
Gemini-3.1 Pro
& -12.371 & -12.082 & 26.7
& -11.298 & -10.543 & 30.3
& -12.274 & -11.731 & 46.8
& -10.593 & -10.139 & 26.6
& -10.871 & -10.179 & 25.7 \\
\bottomrule
\end{tabular}
}
\caption{Comparison of BDRL using different LLM APIs.}
\label{tab:different_llm_api}
\end{table*}

\begin{table*}[t]
\centering
\small
\setlength{\tabcolsep}{1.0pt}
\resizebox{\textwidth}{!}{
\begin{tabular}{l cc cc cc cc cc}
\toprule
\multirow{2}{*}{\textbf{Method}}
& \multicolumn{2}{c}{\textbf{6Y2F}}
& \multicolumn{2}{c}{\textbf{1SYH}}
& \multicolumn{2}{c}{\textbf{4LDE}}
& \multicolumn{2}{c}{\textbf{7JIR}}
& \multicolumn{2}{c}{\textbf{5R84}} \\
\cmidrule(lr){2-3}
\cmidrule(lr){4-5}
\cmidrule(lr){6-7}
\cmidrule(lr){8-9}
\cmidrule(lr){10-11}
& Top-10 & Top-100
& Top-10 & Top-100
& Top-10 & Top-100
& Top-10 & Top-100
& Top-10 & Top-100 \\
\midrule
MolRL-MGPT
& $-10.041$\std{0.193} & $-8.969$\std{0.138}
& $-9.102$\std{0.204} & $-7.955$\std{0.158}
& $-9.361$\std{0.147} & $-8.557$\std{0.130}
& $-9.310$\std{0.149} & $-8.279$\std{0.126}
& $-8.702$\std{0.156} & $-7.916$\std{0.142} \\

REINVENT
& $-9.656$\std{0.304} & $-8.632$\std{0.278}
& $-8.464$\std{0.317} & $-7.355$\std{0.296}
& $-8.713$\std{0.292} & $-7.950$\std{0.263}
& $-8.906$\std{0.320} & $-7.853$\std{0.254}
& $-8.377$\std{0.271} & $-7.459$\std{0.227} \\

ChemRLformer
& $-9.380$\std{0.231} & $-8.426$\std{0.181}
& $-8.893$\std{0.245} & $-7.728$\std{0.198}
& $-9.248$\std{0.183} & $-8.405$\std{0.164}
& $-9.138$\std{0.171} & $-8.246$\std{0.140}
& $-8.314$\std{0.194} & $-7.480$\std{0.153} \\

Mol-AIR
& $-9.786$\std{0.254} & $-8.724$\std{0.162}
& $-8.737$\std{0.279} & $-7.594$\std{0.187}
& $-9.045$\std{0.215} & $-8.311$\std{0.191}
& $-9.075$\std{0.207} & $-8.144$\std{0.154}
& $-8.527$\std{0.225} & $-7.743$\std{0.188} \\

\midrule

BDRL-Vina
& $-9.914$\std{0.209} & $-8.810$\std{0.175}
& $-9.229$\std{0.218} & $-8.001$\std{0.194}
& $-9.539$\std{0.192} & $-8.639$\std{0.165}
& $-9.395$\std{0.187} & $-8.450$\std{0.164}
& $-8.878$\std{0.199} & $-7.972$\std{0.158} \\

BDRL-Boltz (Budgeted)
& $-9.632$\std{0.271} & $-8.730$\std{0.244}
& $-9.917$\std{0.289} & $-9.292$\std{0.205}
& $-10.710$\std{0.258} & $-9.597$\std{0.226}
& $-9.615$\std{0.291} & $-8.836$\std{0.238}
& $-9.442$\std{0.271} & $-8.737$\std{0.214} \\

BDRL-Boltz (Unlimited)
& $-12.831$\std{0.082} & $-12.508$\std{0.061}
& $-11.481$\std{0.094} & $-11.163$\std{0.072}
& $-12.626$\std{0.071} & $-12.284$\std{0.058}
& $-10.722$\std{0.136} & $-10.213$\std{0.092}
& $-11.128$\std{0.107} & $-10.420$\std{0.069} \\

BDRL
& $-12.303$\std{0.122} & $-11.969$\std{0.095}
& $-11.269$\std{0.153} & $-10.737$\std{0.108}
& $-12.151$\std{0.106} & $-11.746$\std{0.089}
& $-10.603$\std{0.141} & $-10.106$\std{0.116}
& $-10.863$\std{0.152} & $-10.168$\std{0.134} \\
\bottomrule
\end{tabular}
}
\caption{Binding affinity comparison of different methods on five protein targets. Each result is reported as mean with standard deviation over three independent runs.}
\label{tab:main_affinity}
\end{table*}

\begin{table}[t]
\centering
\small
\setlength{\tabcolsep}{3.5pt}
\resizebox{\linewidth}{!}{
\begin{tabular}{l ccccc}
\toprule
\textbf{Method}
& \textbf{6Y2F}
& \textbf{1SYH}
& \textbf{4LDE}
& \textbf{7JIR}
& \textbf{5R84} \\
\midrule
MolRL-MGPT   & $25.9$\std{1.2} & $26.7$\std{1.4} & $29.9$\std{1.6} & $25.1$\std{1.4} & $23.8$\std{1.1} \\
REINVENT     & $11.0$\std{0.4} & $10.8$\std{0.4} & $11.5$\std{0.4} & $11.2$\std{0.5} & $10.6$\std{0.3} \\
ChemRLformer & $16.2$\std{0.6} & $15.4$\std{0.6} & $17.5$\std{0.7} & $15.6$\std{0.5} & $15.4$\std{0.5} \\
Mol-AIR      & $14.4$\std{0.4} & $14.3$\std{0.5} & $16.0$\std{0.6} & $14.1$\std{0.3} & $14.6$\std{0.4} \\
\midrule
BDRL-Vina               & $12.7$\std{0.5} & $12.7$\std{0.4} & $13.8$\std{0.5} & $13.1$\std{0.4} & $12.9$\std{0.3} \\
BDRL-Boltz (Budgeted)  & $26.0$\std{0.0} & $30.0$\std{0.0} & $47.0$\std{0.0} & $27.0$\std{0.0} & $26.0$\std{0.0} \\
BDRL-Boltz (Unlimited) & $360.9$\std{15.2} & $457.3$\std{18.5} & $1031.0$\std{32.4} & $405.3$\std{17.8} & $384.4$\std{16.1} \\
BDRL                    & $26.9$\std{1.4} & $29.7$\std{1.8} & $46.3$\std{2.4} & $26.5$\std{1.6} & $25.8$\std{1.3} \\
\bottomrule
\end{tabular}
}
\caption{GPU-hours comparison of different methods. Each result is reported as mean with standard deviation over three independent runs.}
\label{tab:main_hours}
\end{table}

Specifically, 1SYH is an ionotropic glutamate receptor implicated in neurological and psychiatric disorders, including Alzheimer's disease, Parkinson's disease, and epilepsy. 6Y2F corresponds to the main protease of SARS-CoV-2, which plays a crucial role in viral RNA translation during SARS-CoV-2 infection. 4LDE represents the $\beta_2$-adrenoceptor GPCR, a membrane-spanning receptor that binds adrenaline and mediates physiological responses such as muscle relaxation and bronchodilation. In addition, 7JIR and 5R84 also correspond to the main protease of SARS-CoV-2. The three-dimensional structures of these proteins are shown in Figure~\ref{fig:proteins}.

\section{Robustness to Different LLM Backends}
\label{appendix:apis}

Since the proposed Pro-Filter and Fideli-Refiner agents are implemented with LLM APIs, their decisions may be influenced by the prior knowledge and inherent biases of the underlying language models. To examine this concern, we further evaluate the robustness of BDRL by replacing the LLM backend with different APIs while keeping all other components and experimental settings unchanged.
Specifically, we compare three representative LLM backends, including GPT-4o, GPT-5.1, and Gemini-3.1 Pro. The results are summarized in Table~\ref{tab:different_llm_api}.

As shown in Table~\ref{tab:different_llm_api}, BDRL achieves consistently strong performance across different LLM backends. Across the five protein targets, the Top-10 and Top-100 binding affinities obtained with GPT-4o, GPT-5.1, and Gemini-3.1 Pro show only minor variations. For example, on 6Y2F, the Top-10 binding affinities are $-12.303$, $-12.397$, and $-12.371$, respectively, while the corresponding Top-100 results also remain close. Similar trends can be observed on the other targets, indicating that the optimization performance of BDRL is not strongly dependent on a specific LLM backend.
In addition, the total GPU-hours are also comparable across different LLM backends. This suggests that replacing the LLM backends does not introduce substantial additional computational overhead. Overall, these results demonstrate that the proposed framework is robust to different LLM backends. Although LLM agents may inevitably encode certain model-specific prior knowledge, BDRL selects samples based on multiple complementary perspectives, rather than relying solely on prior knowledge, thereby mitigating the impact of such biases on the drug design process.

\section{Details of the Main Results}
\label{app:std_results}

To further assess the stability of different methods, we report the standard deviations of the main experimental results over three independent runs. Table~\ref{tab:main_affinity} presents the Top-10 and Top-100 Boltz-2 binding affinities for different methods, and Table~\ref{tab:main_hours} reports the corresponding GPU-hour cost.
The results show that BDRL not only achieves consistently strong performance across different protein targets, but also exhibits small standard deviations across independent runs, indicating stable and reliable optimization behavior. Compared with single-fidelity baselines and its variants, BDRL maintains substantially better high-fidelity binding affinity with lower variance.

\section{Details of the Case Study on Representative Molecules}
\label{appendix:case_study}

\begin{table*}[htbp]
\centering
\caption{Representative molecules against the protein targets generated by BDRL.}
\label{tab:representative_molecules}
\resizebox{\textwidth}{!}{
\setlength{\tabcolsep}{3pt}
\renewcommand{\arraystretch}{1.2}
\begin{tabular}{@{} l | ccccc @{}}
\toprule
\textbf{Target \& Score} & \textbf{Mol-1} & \textbf{Mol-2} & \textbf{Mol-3} & \textbf{Mol-4} & \textbf{Mol-5}\\
\midrule
6Y2F &
\includegraphics[width=3cm, height=1.2cm, keepaspectratio, valign=c]{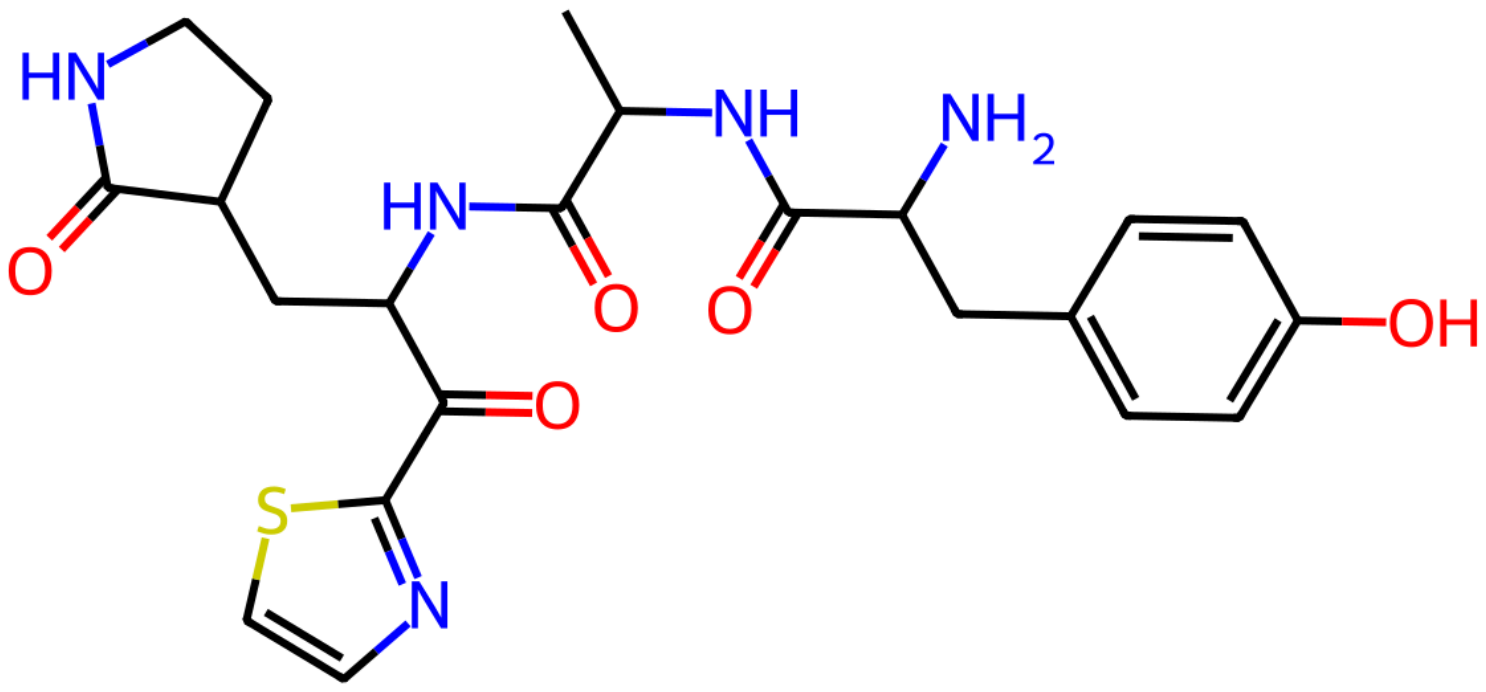} &
\includegraphics[width=3cm, height=1.2cm, keepaspectratio, valign=c]{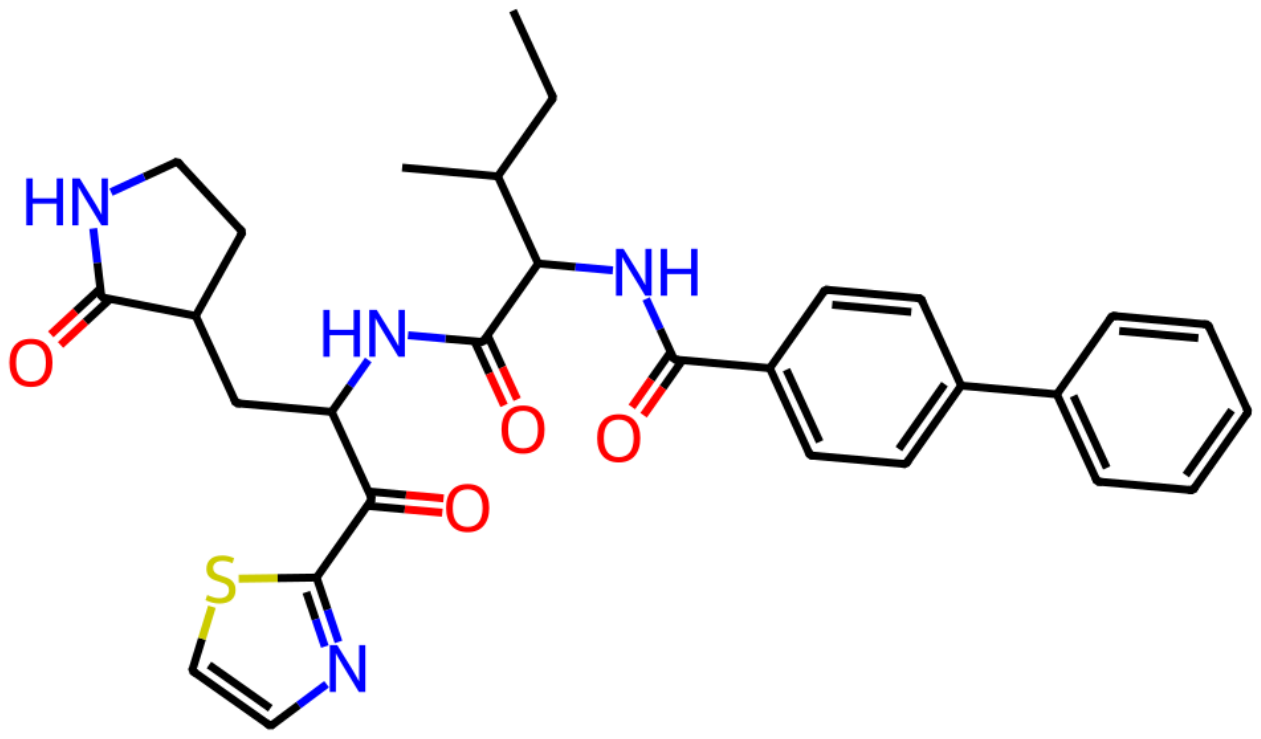} &
\includegraphics[width=3cm, height=1.2cm, keepaspectratio, valign=c]{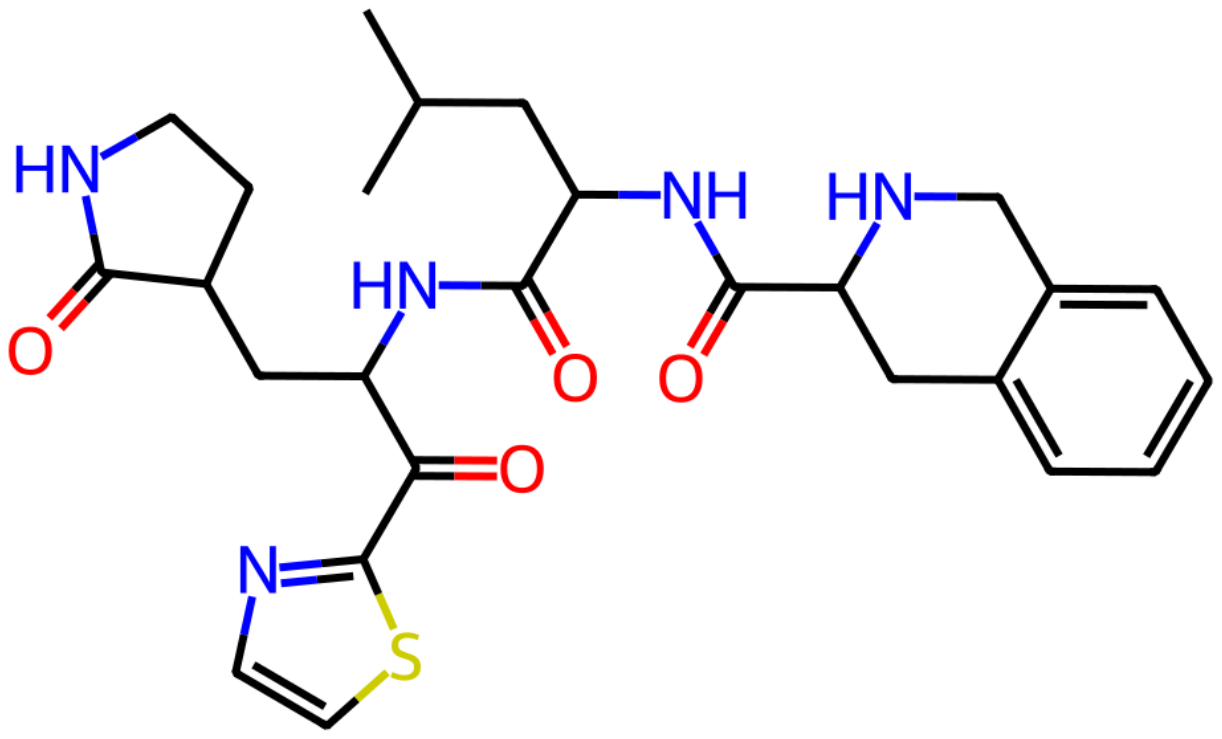} &
\includegraphics[width=3cm, height=1.2cm, keepaspectratio, valign=c]{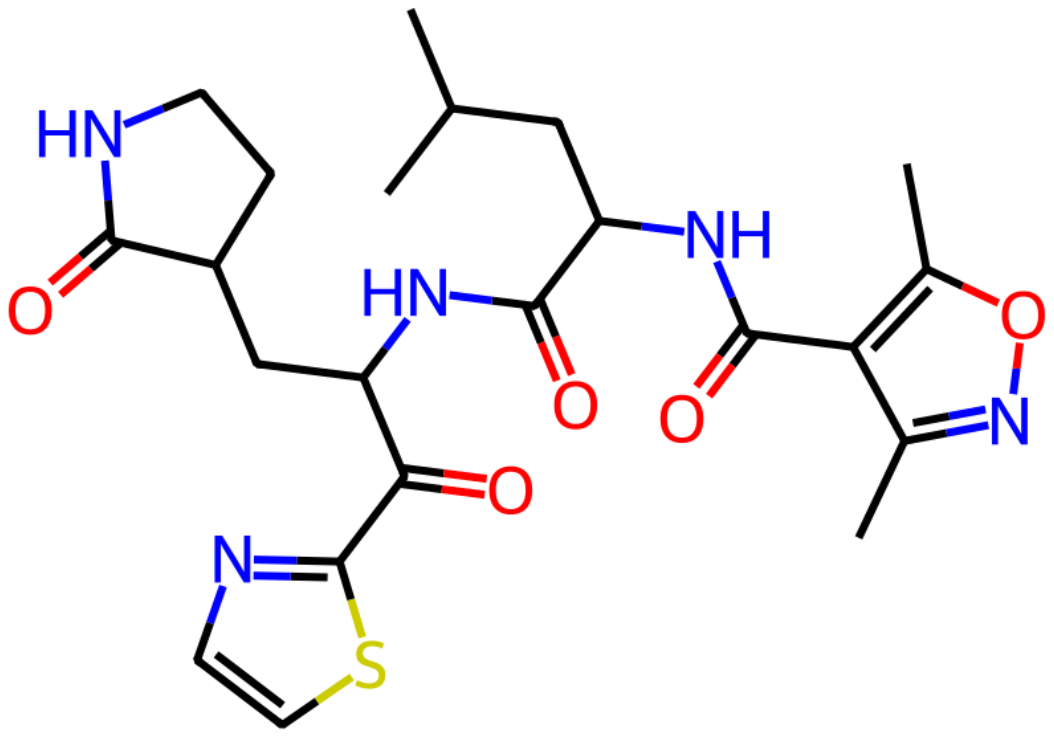} &
\includegraphics[width=3cm, height=1.2cm, keepaspectratio, valign=c]{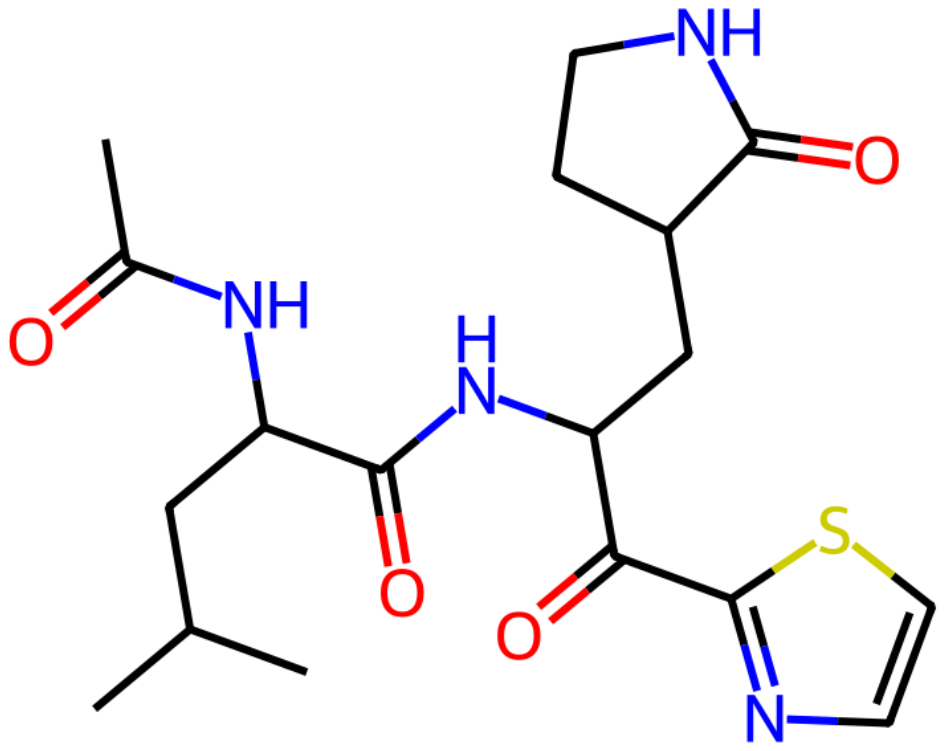} \\
\hline
Binding Affinity ($\downarrow$) & -12.508 & -12.193 & -12.175 & -12.131 & -12.129\\
QED Score ($\uparrow$) & 0.306 & 0.324 & 0.359 & 0.445 & 0.538\\
SA Score ($\downarrow$) & 3.848 & 3.726 & 4.052 & 3.867 & 3.705\\
\midrule
1SYH &
\includegraphics[width=3cm, height=1.2cm, keepaspectratio, valign=c]{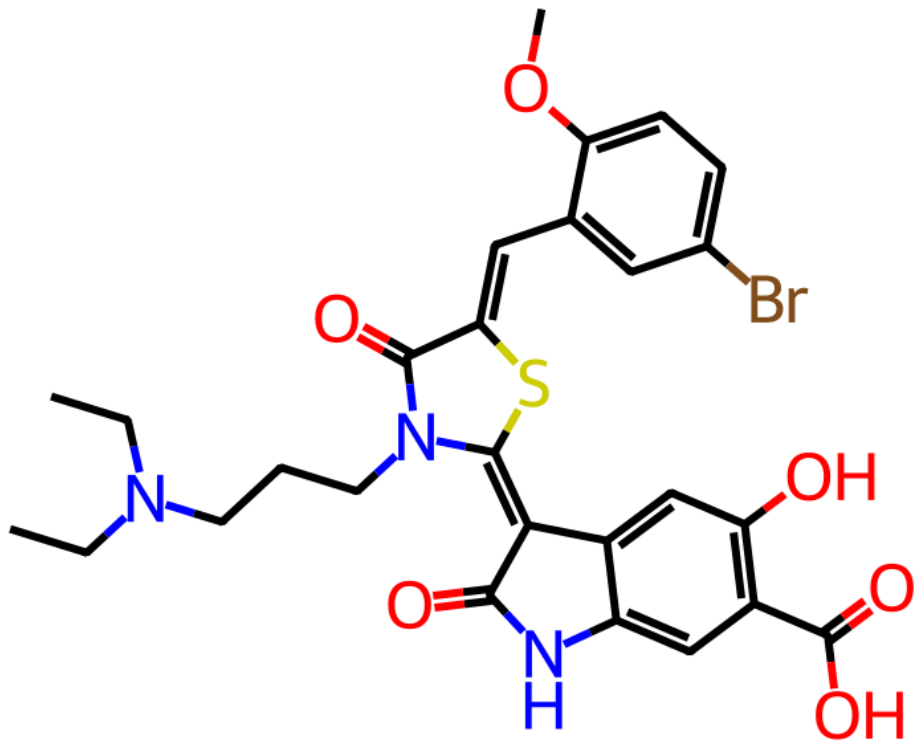} &
\includegraphics[width=3cm, height=1.2cm, keepaspectratio, valign=c]{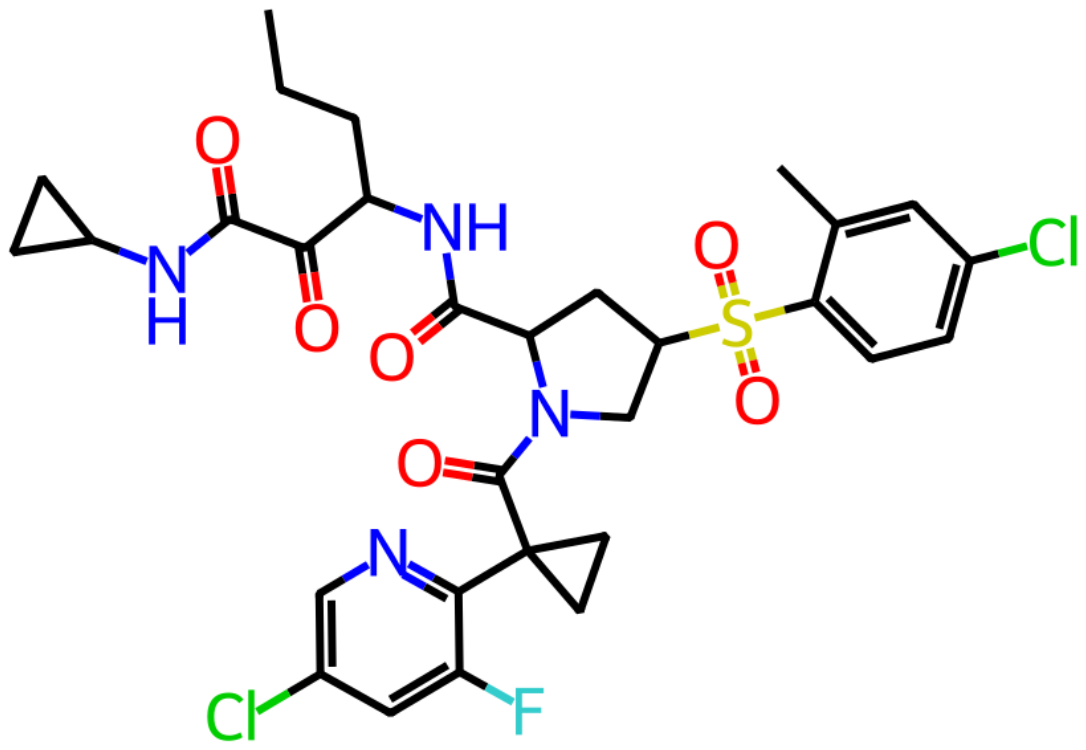} &
\includegraphics[width=3cm, height=1.2cm, keepaspectratio, valign=c]{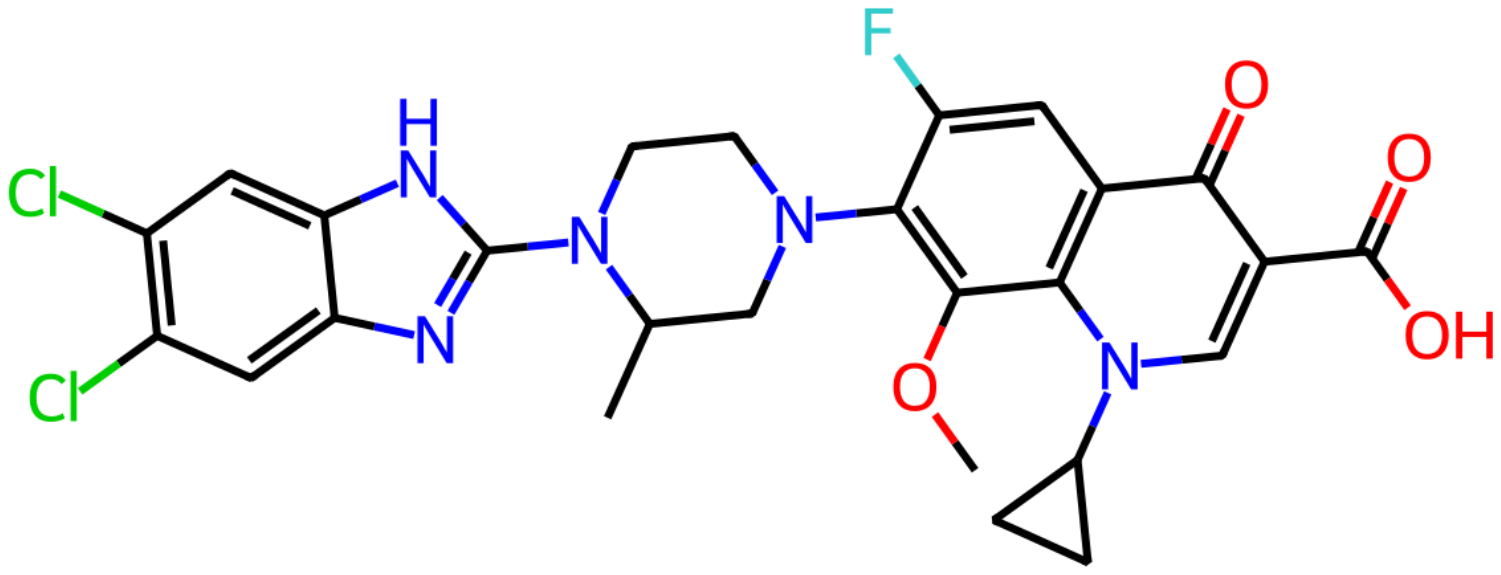} &
\includegraphics[width=3cm, height=1.2cm, keepaspectratio, valign=c]{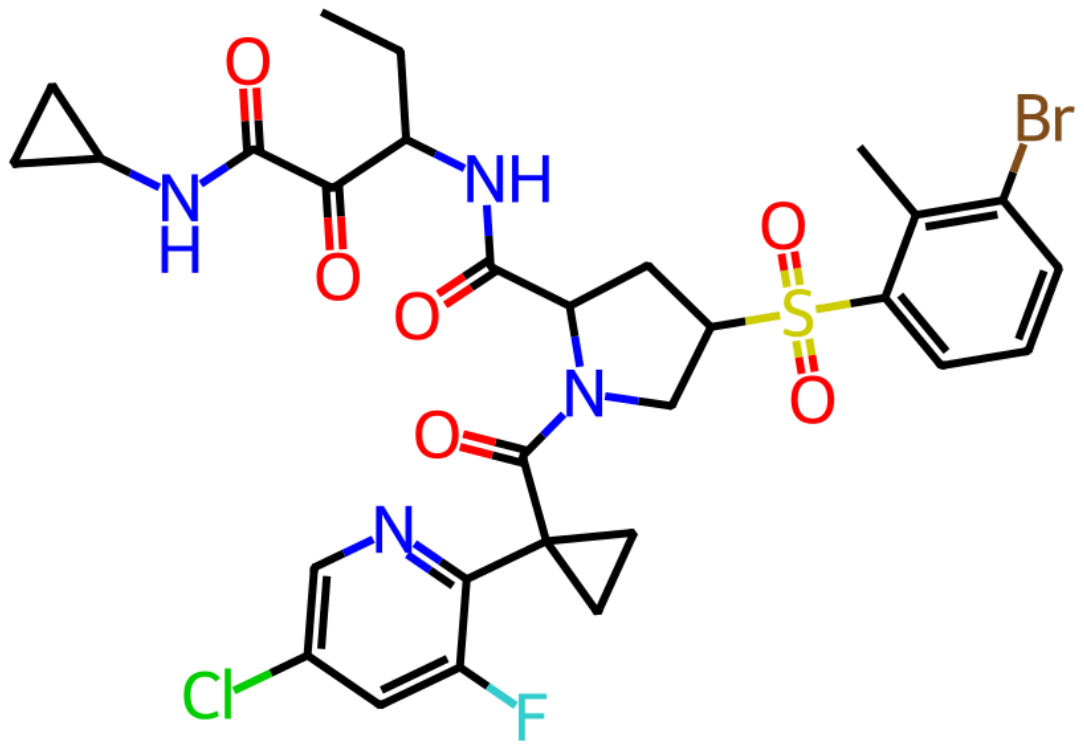} &
\includegraphics[width=3cm, height=1.2cm, keepaspectratio, valign=c]{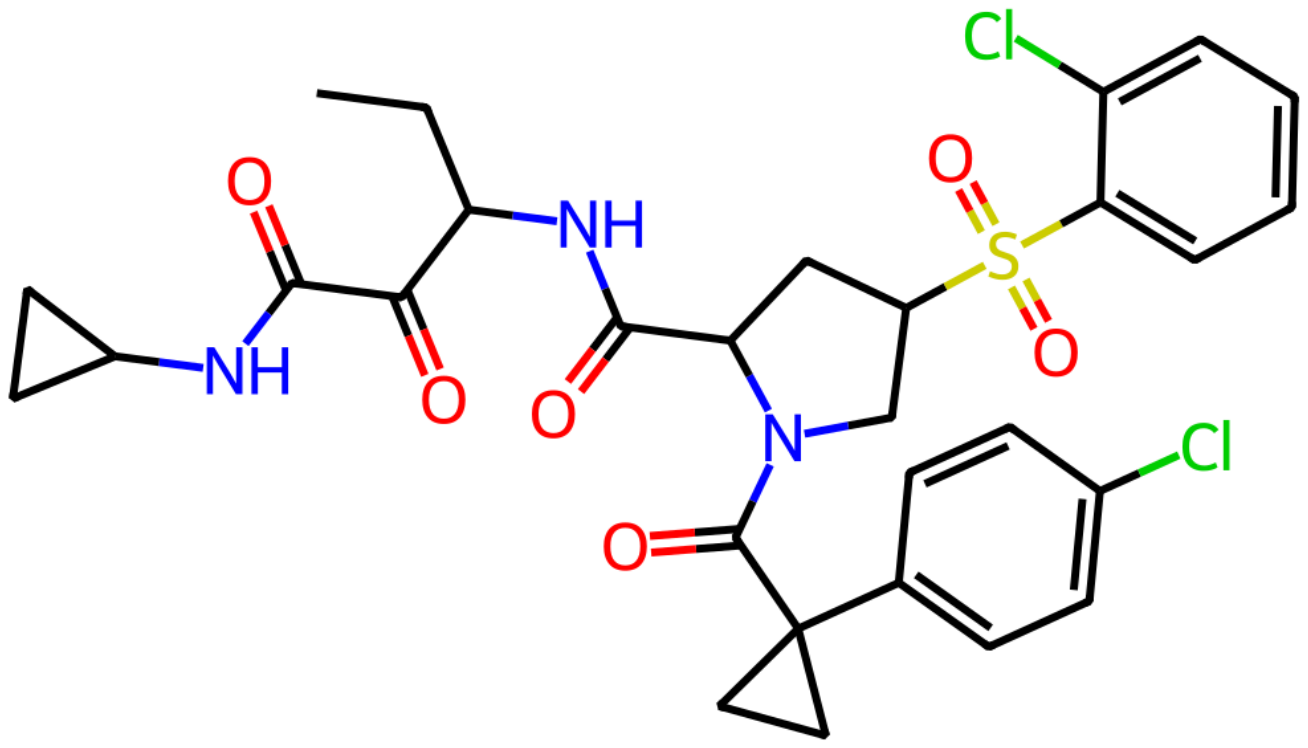} \\
\hline
Binding Affinity ($\downarrow$) & -11.381 & -11.380 & -11.319 & -11.136 & -11.007\\
QED Score ($\uparrow$) & 0.322 & 0.350 & 0.351 & 0.364 & 0.393\\
SA Score ($\downarrow$) & 3.032 & 4.187 & 3.473 & 4.289 & 3.801\\
\midrule
4LDE &
\includegraphics[width=3cm, height=1.2cm, keepaspectratio, valign=c]{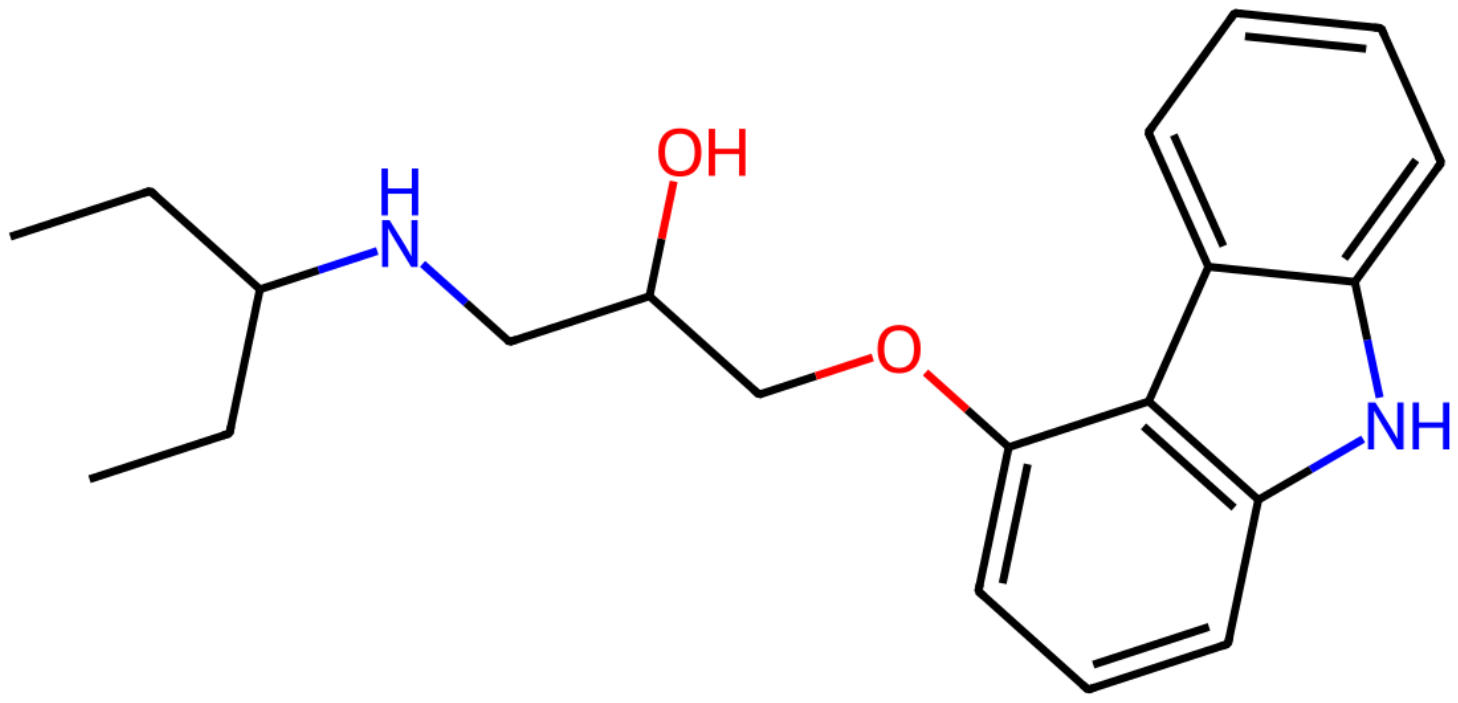} &
\includegraphics[width=3cm, height=1.2cm, keepaspectratio, valign=c]{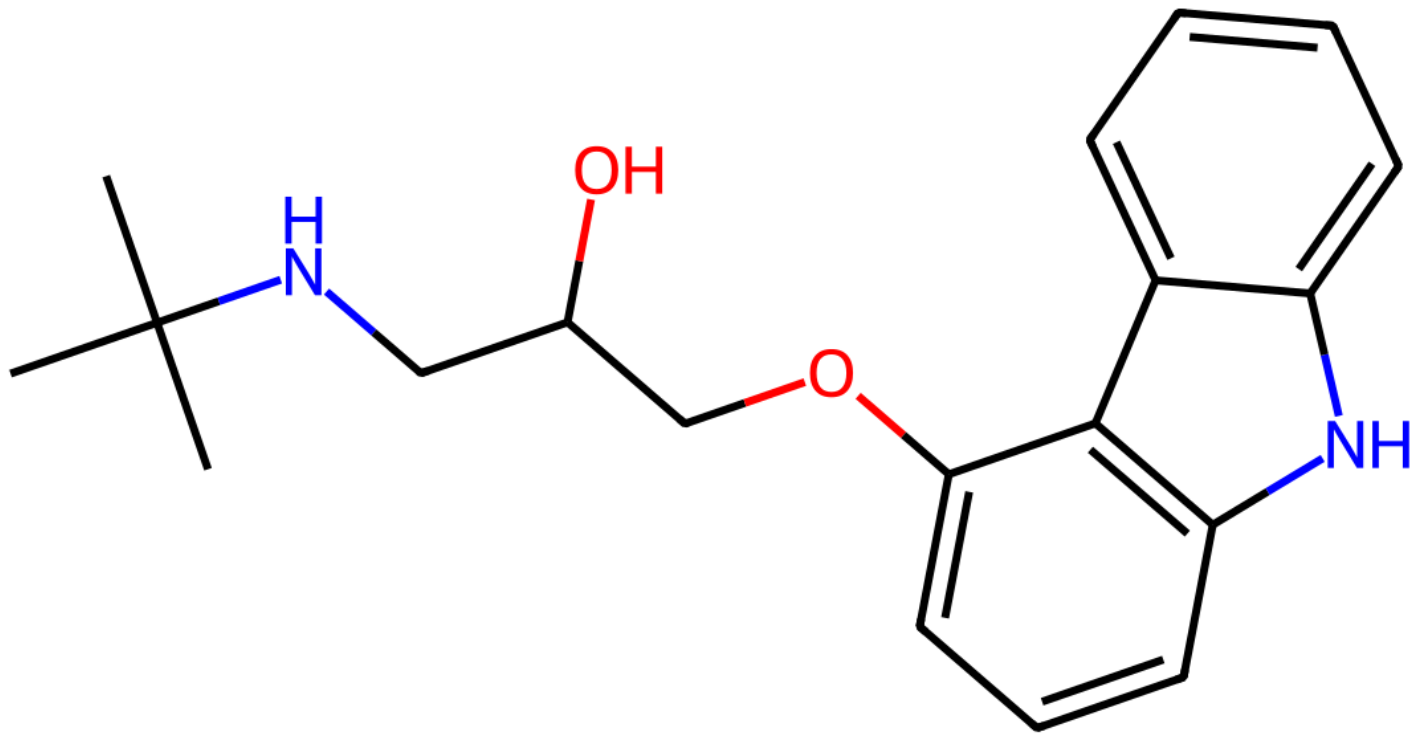} &
\includegraphics[width=3cm, height=1.2cm, keepaspectratio, valign=c]{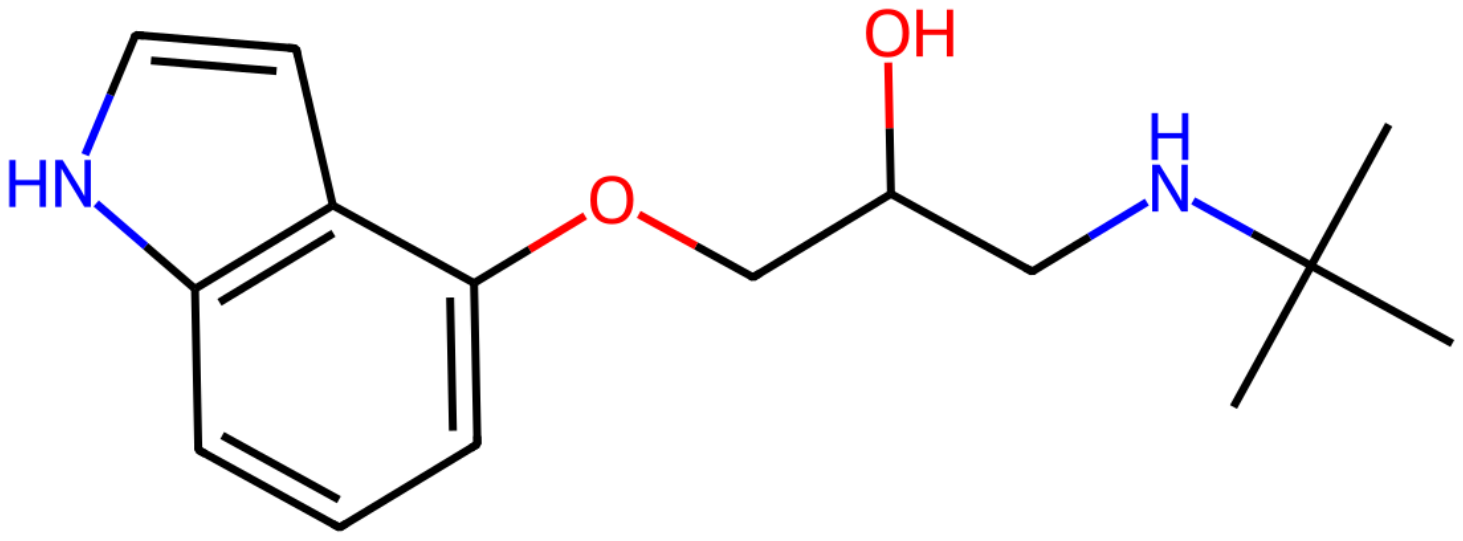} &
\includegraphics[width=3cm, height=1.2cm, keepaspectratio, valign=c]{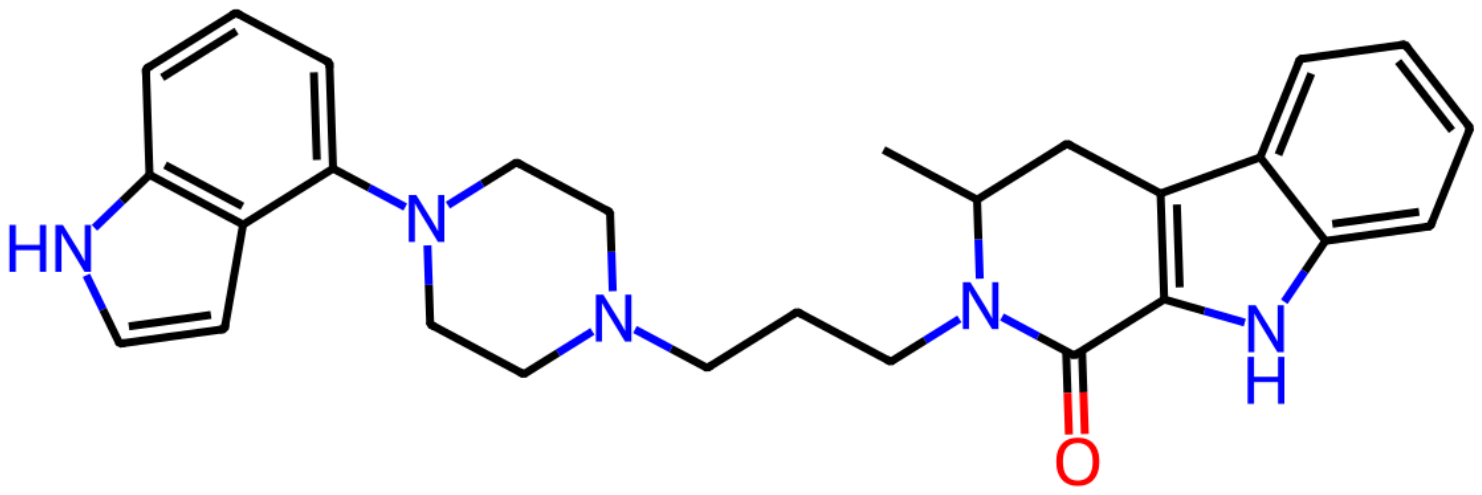} &
\includegraphics[width=3cm, height=1.2cm, keepaspectratio, valign=c]{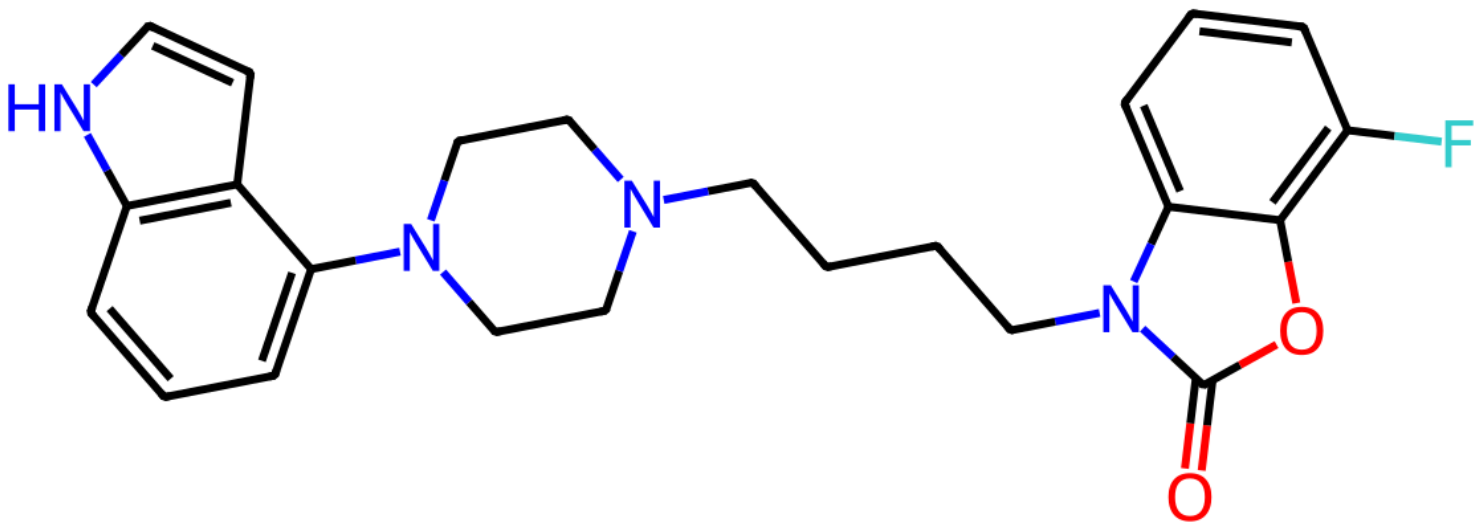} \\
\hline
Binding Affinity ($\downarrow$) & -13.477 & -13.194 & -12.249 & -11.938 & -11.822\\
QED Score ($\uparrow$) & 0.589 & 0.676 & 0.775 & 0.487 & 0.493\\
SA Score ($\downarrow$) & 2.748 & 2.666 & 2.714 & 3.103 & 2.546\\
\midrule
7JIR &
\includegraphics[width=3cm, height=1.2cm, keepaspectratio, valign=c]{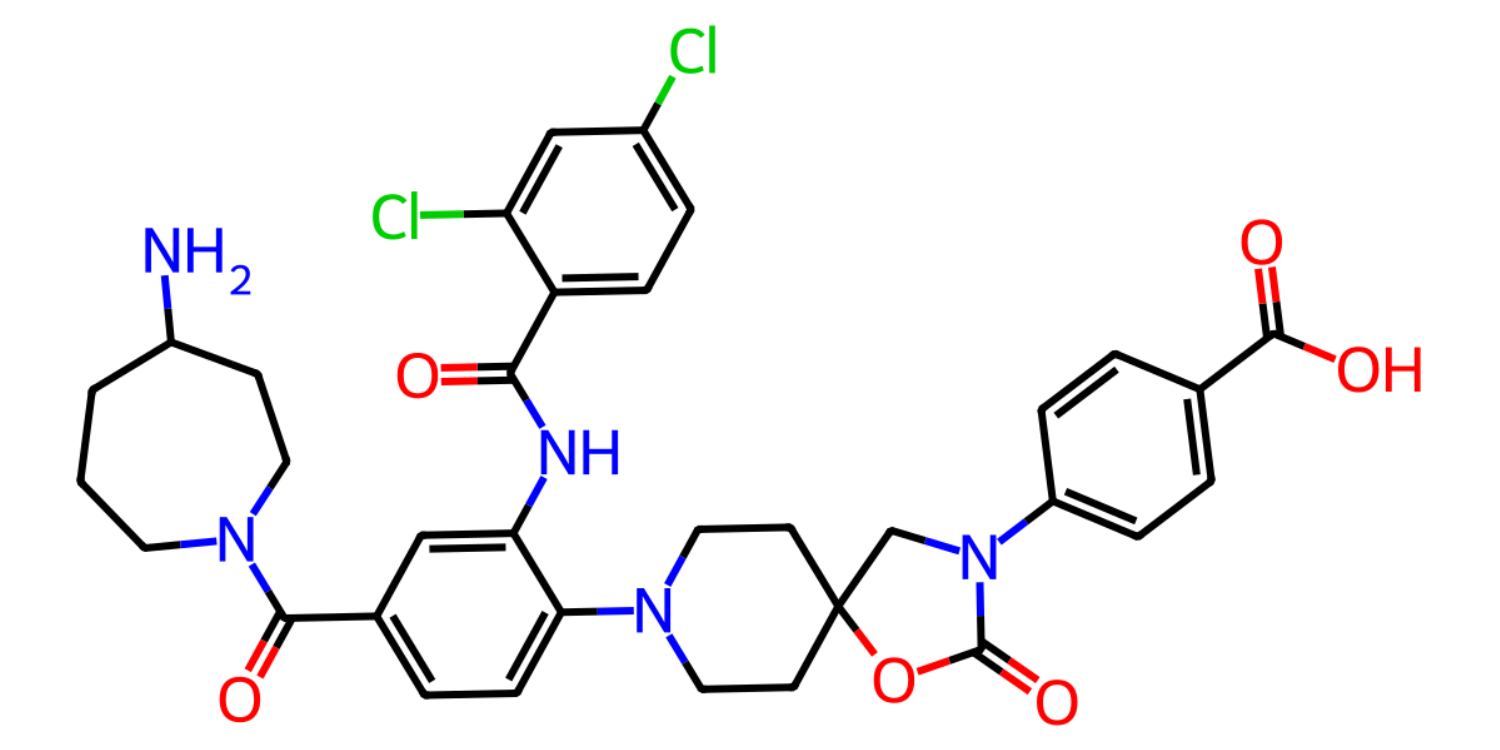} &
\includegraphics[width=3cm, height=1.2cm, keepaspectratio, valign=c]{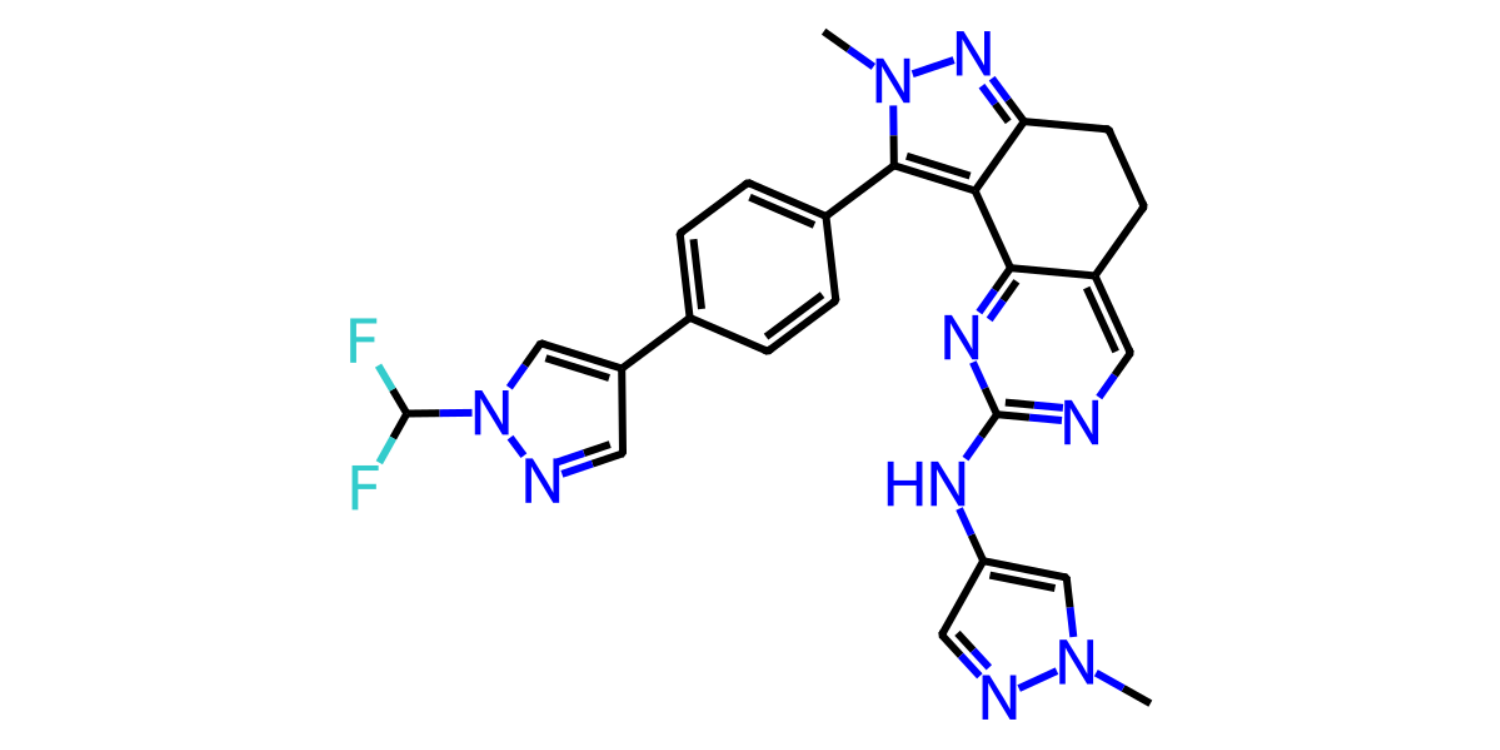} &
\includegraphics[width=3cm, height=1.2cm, keepaspectratio, valign=c]{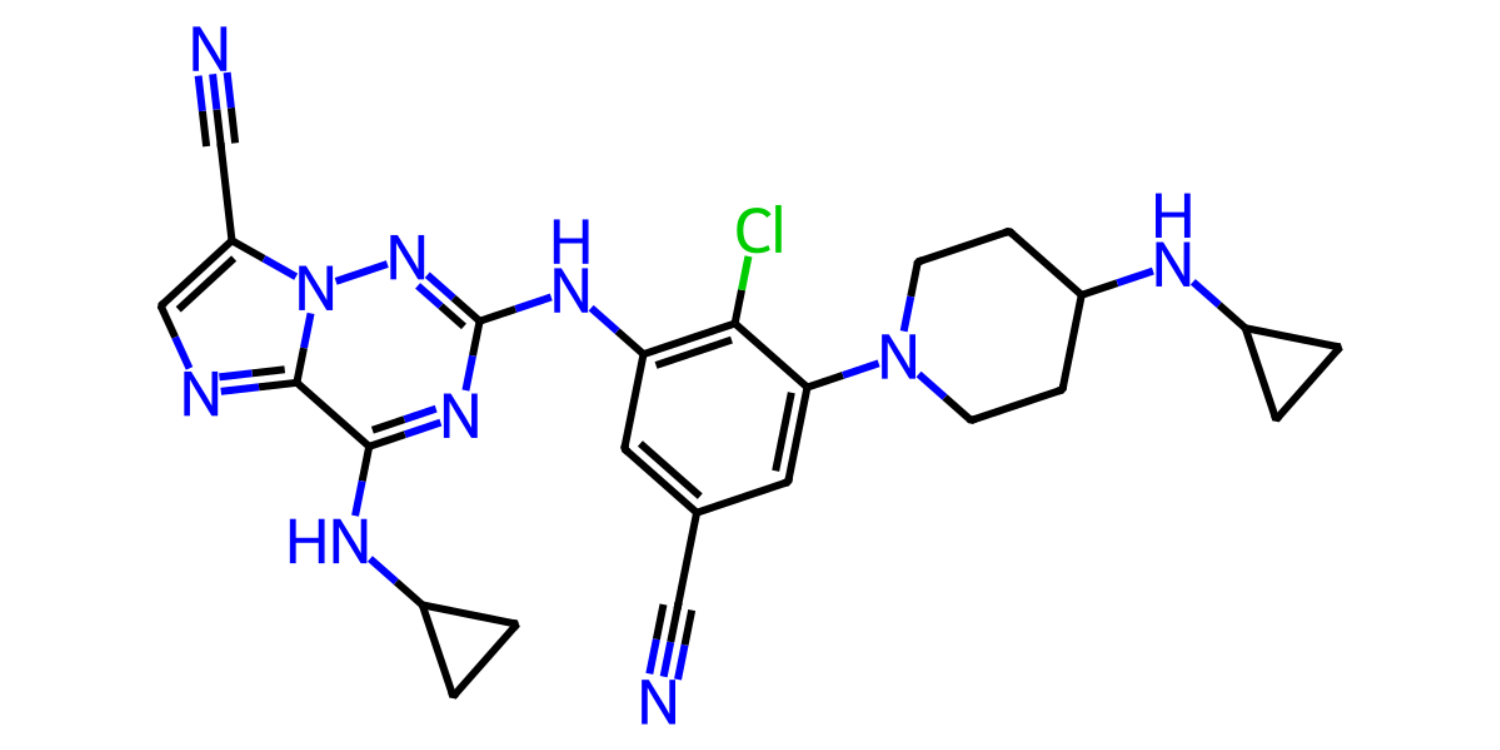} &
\includegraphics[width=3cm, height=1.2cm, keepaspectratio, valign=c]{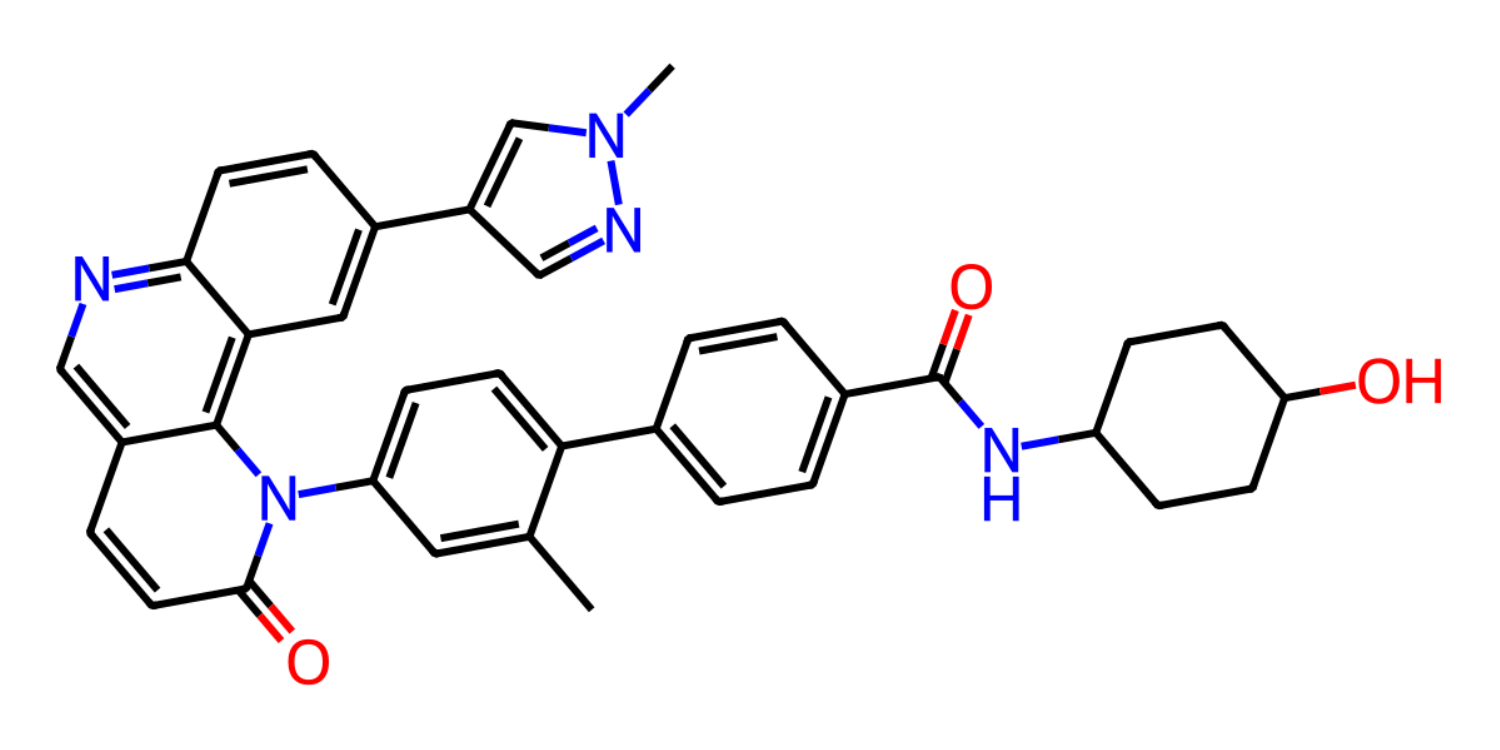} &
\includegraphics[width=3cm, height=1.2cm, keepaspectratio, valign=c]{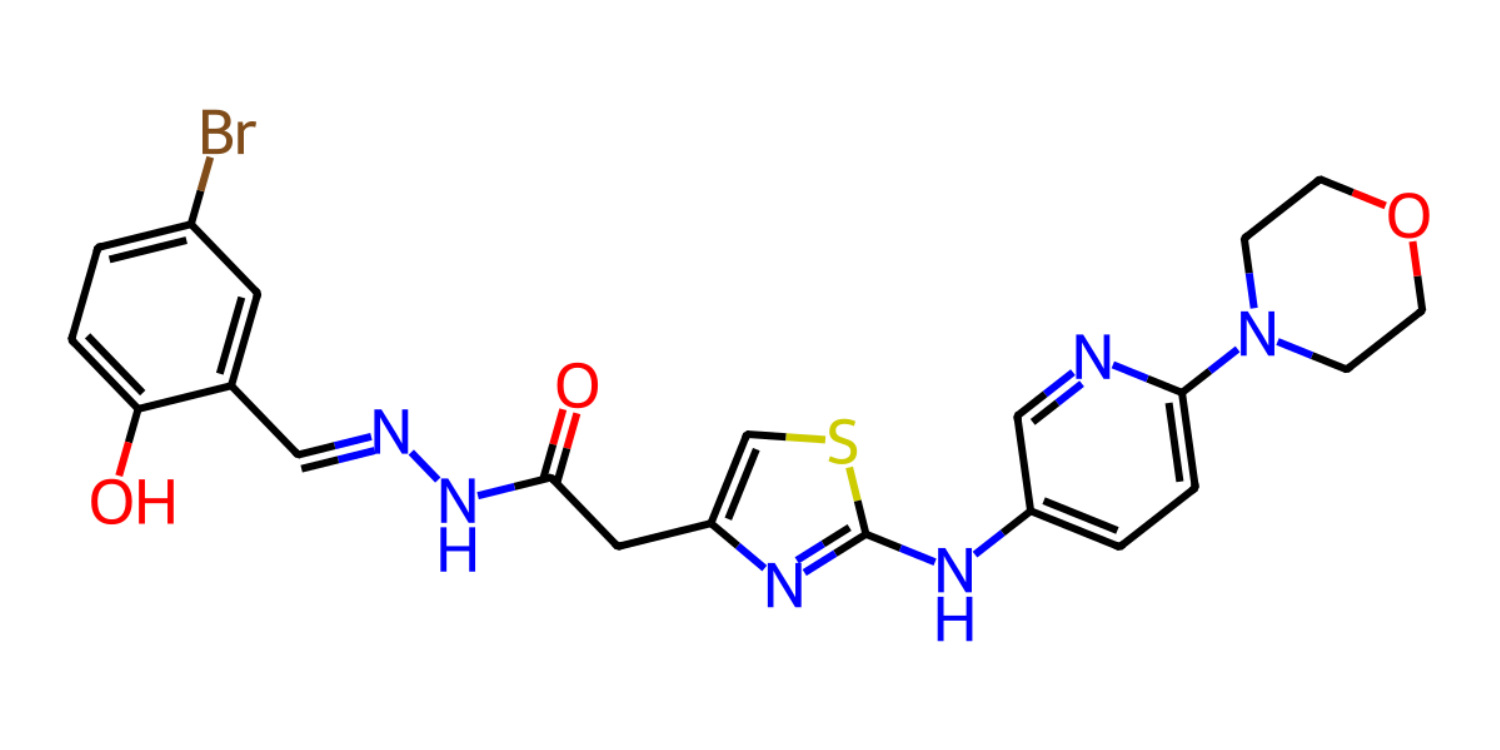} \\
\hline
Binding Affinity ($\downarrow$) & -10.767 & -10.655 & -10.639 & -10.625 & -10.608\\
QED Score ($\uparrow$) & 0.292 & 0.407 & 0.456 & 0.244 & 0.326\\
SA Score ($\downarrow$) & 3.766 & 3.169 & 3.278 & 2.879 & 2.648\\
\midrule
5R84 &
\includegraphics[width=3cm, height=1.2cm, keepaspectratio, valign=c]{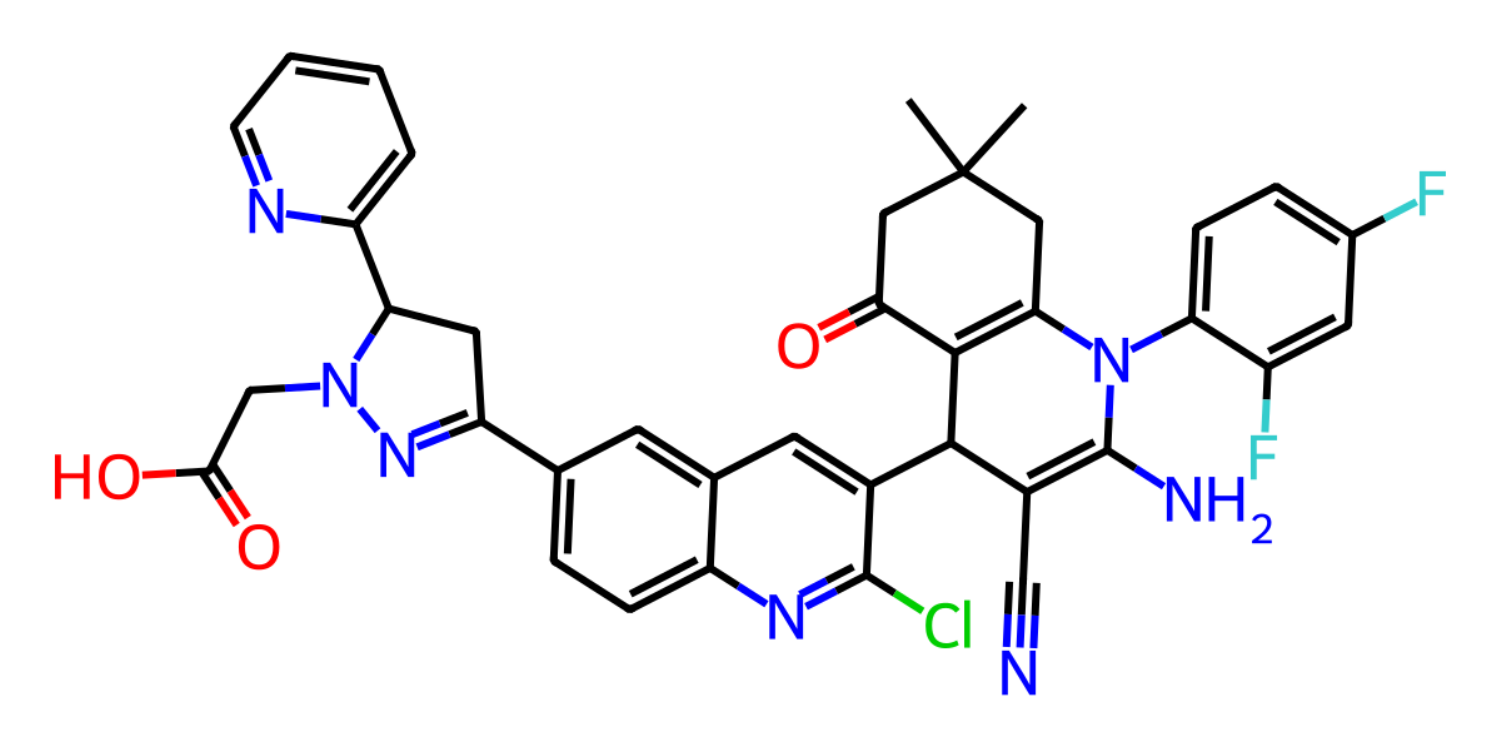} &
\includegraphics[width=3cm, height=1.2cm, keepaspectratio, valign=c]{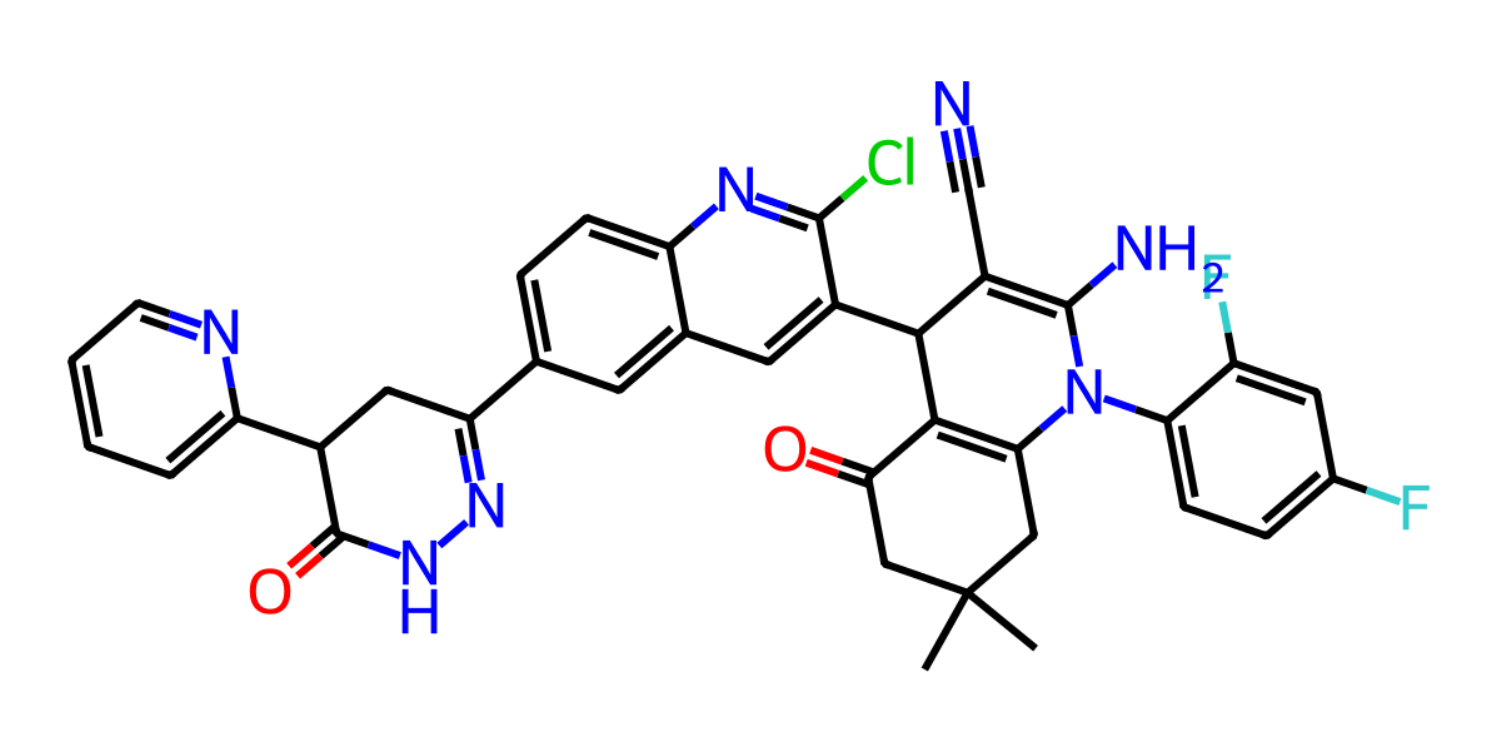} &
\includegraphics[width=3cm, height=1.2cm, keepaspectratio, valign=c]{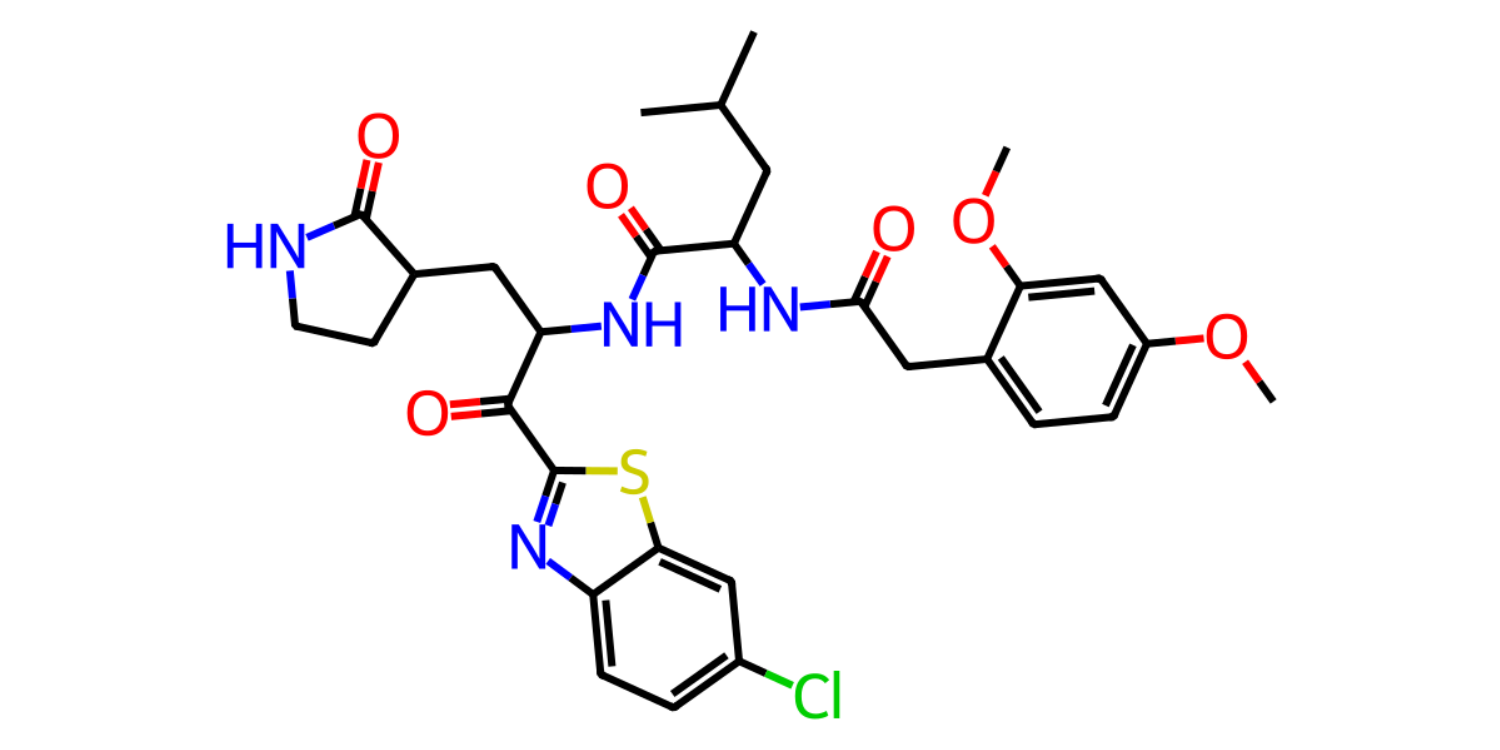} &
\includegraphics[width=3cm, height=1.2cm, keepaspectratio, valign=c]{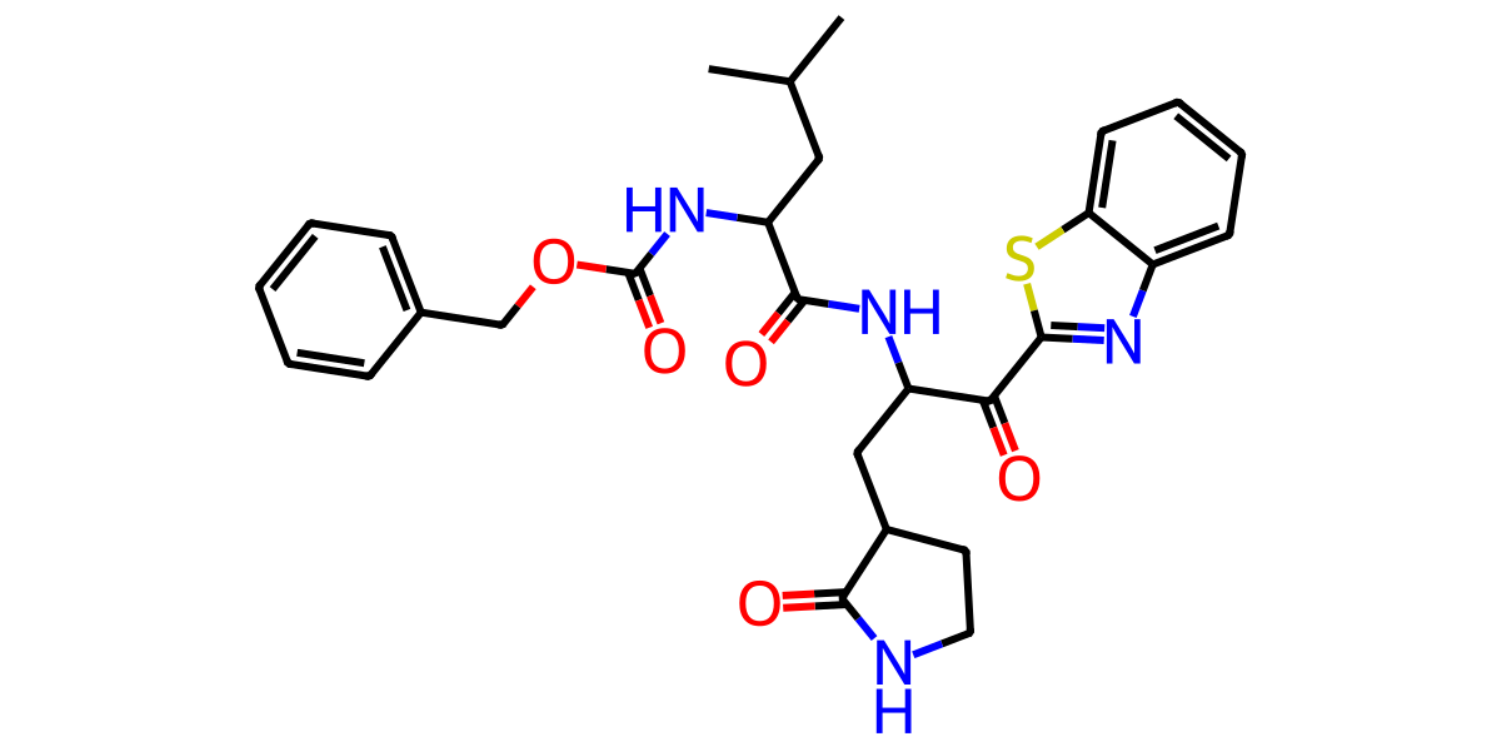} &
\includegraphics[width=3cm, height=1.2cm, keepaspectratio, valign=c]{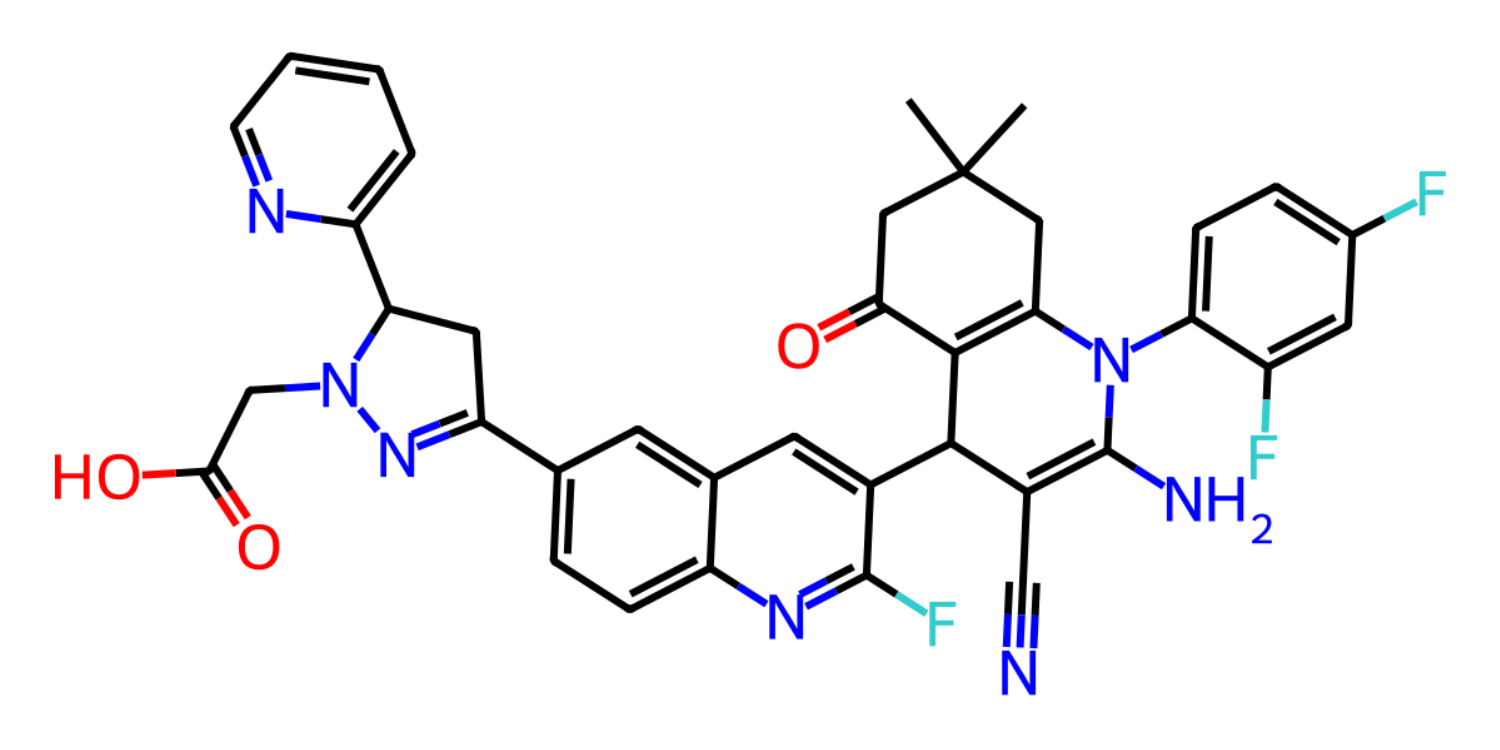} \\
\hline
Binding Affinity ($\downarrow$) & -11.132 & -10.960 & -10.872 & -10.843 & -10.821\\
QED Score ($\uparrow$) & 0.210 & 0.238 & 0.248 & 0.320 & 0.227\\
SA Score ($\downarrow$) & 4.217 & 4.190 & 3.804 & 3.594 & 4.280\\
\bottomrule
\end{tabular}
}
\end{table*}

Table~\ref{tab:representative_molecules} presents the detailed molecular structures of the top five representative molecules selected for each protein target. In addition to high-fidelity binding affinity, we also report two commonly used chemical quality metrics: (i) QED (Quantitative Estimate of Drug-likeness), which quantifies the drug-likeness of a molecule based on the concept of the desirability of eight molecular properties, ranging from 0 to 1; and (ii) SA (Synthetic Accessibility), which evaluates synthesis difficulty by combining fragment contributions and structural complexity, ranging from 1 to 10.

As shown in Table~\ref{tab:representative_molecules}, the representative molecules exhibit strong binding interactions with their respective protein targets, indicating effective molecular binding. Furthermore, most molecules maintain favorable QED scores, suggesting good drug-likeness. The SA scores, ranging from 2.546 to 4.289, indicate that the molecules are synthetically feasible. These results demonstrate that BDRL not only generates high-affinity molecules but also produces candidates with practical drug-like properties and synthetic feasibility. The following are the SMILES representations for different targets.

\paragraph{6Y2F.}
The five representative molecules for the 6Y2F target are shown in Table~\ref{tab:representative_molecules}, and the SMILES representations are as follows:
\begin{itemize}
    \item \textbf{Mol-1:} \seqsplit{CC(NC(=O)C(N)Cc1ccc(O)cc1)C(=O)NC(CC1CCNC1=O)C(=O)c1nccs1}
    \item \textbf{Mol-2:} \seqsplit{CCC(C)C(NC(=O)c1ccc(-c2ccccc2)cc1)C(=O)NC(CC1CCNC1=O)C(=O)c1nccs1}
    \item \textbf{Mol-3:} \seqsplit{CC(C)CC(NC(=O)C1Cc2ccccc2CN1)C(=O)NC(CC1CCNC1=O)C(=O)c1nccs1}
    \item \textbf{Mol-4:} \seqsplit{Cc1noc(C)c1C(=O)NC(CC(C)C)C(=O)NC(CC1CCNC1=O)C(=O)c1nccs1}
    \item \textbf{Mol-5:} \seqsplit{CC(=O)NC(CC(C)C)C(=O)NC(CC1CCNC1=O)C(=O)c1nccs1}
\end{itemize}

\paragraph{1SYH.}
The five representative molecules for the 1SYH target are shown in Table~\ref{tab:representative_molecules}, and the SMILES representations are as follows:
\begin{itemize}
    \item \textbf{Mol-1:} \seqsplit{CCN(CC)CCCn1c(=C2C(=O)Nc3cc(C(=O)O)c(O)cc32)sc(=Cc2cc(Br)ccc2OC)c1=O}
    \item \textbf{Mol-2:} \seqsplit{CCCC(NC(=O)C1CC(S(=O)(=O)c2ccc(Cl)cc2C)CN1C(=O)C1(c2ncc(Cl)cc2F)CC1)C(=O)C(=O)NC1CC1}
    \item \textbf{Mol-3:} \seqsplit{COc1c(N2CCN(c3nc4cc(Cl)c(Cl)cc4[nH]3)C(C)C2)c(F)cc2c(=O)c(C(=O)O)cn(C3CC3)c12}
    \item \textbf{Mol-4:} \seqsplit{CCC(NC(=O)C1CC(S(=O)(=O)c2cccc(Br)c2C)CN1C(=O)C1(c2ncc(Cl)cc2F)CC1)C(=O)C(=O)NC1CC1}
    \item \textbf{Mol-5:} \seqsplit{CCC(NC(=O)C1CC(S(=O)(=O)c2ccccc2Cl)CN1C(=O)C1(c2ccc(Cl)cc2)CC1)C(=O)C(=O)NC1CC1}
\end{itemize}

\paragraph{4LDE.}
The five representative molecules for the 4LDE target are shown in Table~\ref{tab:representative_molecules}, and the SMILES representations are as follows:
\begin{itemize}
    \item \textbf{Mol-1:} \seqsplit{CCC(CC)NCC(O)COc1cccc2[nH]c3ccccc3c12}
    \item \textbf{Mol-2:} \seqsplit{CC(C)(C)NCC(O)COc1cccc2[nH]c3ccccc3c12}
    \item \textbf{Mol-3:} \seqsplit{CC(C)(C)NCC(O)COc1cccc2[nH]ccc12}
    \item \textbf{Mol-4:} \seqsplit{CC1Cc2c([nH]c3ccccc23)C(=O)N1CCCN1CCN(c2cccc3[nH]ccc23)CC1}
    \item \textbf{Mol-5:} \seqsplit{O=c1oc2c(F)cccc2n1CCCCN1CCN(c2cccc3[nH]ccc23)CC1}
\end{itemize}

\paragraph{7JIR.}
The five representative molecules for the 7JIR target are shown in Table~\ref{tab:representative_molecules}, and the SMILES representations are as follows:
\begin{itemize}
    \item \textbf{Mol-1:} \seqsplit{NC1CCCN(C(=O)c2ccc(N3CCC4(CC3)CN(c3ccc(C(=O)O)cc3)C(=O)O4)c(NC(=O)c3ccc(Cl)cc3Cl)c2)CC1}
    \item \textbf{Mol-2:} \seqsplit{Cn1cc(Nc2ncc3c(n2)-c2c(nn(C)c2-c2ccc(-c4cnn(C(F)F)c4)cc2)CC3)cn1}
    \item \textbf{Mol-3:} \seqsplit{NCc1cc(Nc2nc(NC3CC3)c3ncc(CN)n3n2)c(Cl)c(N2CCC(NC3CC3)CC2)c1}
    \item \textbf{Mol-4:} \seqsplit{Cc1cc(-n2c(=O)ccc3cnc4ccc(-c5cnn(C)c5)cc4c32)ccc1-c1ccc(C(=O)NC2CCC(O)CC2)cc1}
    \item \textbf{Mol-5:} \seqsplit{O=C(Cc1csc(Nc2ccc(N3CCOCC3)nc2)n1)NN=Cc1cc(Br)ccc1O}
\end{itemize}

\paragraph{5R84.}
The five representative molecules for the 5R84 target are shown in Table~\ref{tab:representative_molecules}, and the SMILES representations are as follows:
\begin{itemize}
    \item \textbf{Mol-1:} \seqsplit{CC1(C)CC(=O)C2=C(C1)N(c1ccc(F)cc1F)C(N)=C(CN)C2c1cc2cc(C3=NN(CC(=O)O)C(c4ccccn4)C3)ccc2nc1Cl}
    \item \textbf{Mol-2:} \seqsplit{CC1(C)CC(=O)C2=C(C1)N(c1ccc(F)cc1F)C(N)=C(CN)C2c1cc2cc(C3=NNC(=O)C(c4ccccn4)C3)ccc2nc1Cl}
    \item \textbf{Mol-3:} \seqsplit{COc1ccc(CC(=O)NC(CC(C)C)C(=O)NC(CC2CCNC2=O)C(=O)c2nc3ccc(Cl)cc3s2)c(OC)c1}
    \item \textbf{Mol-4:} \seqsplit{CC(C)CC(NC(=O)OCc1ccccc1)C(=O)NC(CC1CCNC1=O)C(=O)c1nc2ccccc2s1}
    \item \textbf{Mol-5:} \seqsplit{CC1(C)CC(=O)C2=C(C1)N(c1ccc(F)cc1F)C(N)=C(CN)C2c1cc2cc(C3=NN(CC(=O)O)C(c4ccccn4)C3)ccc2nc1F}
\end{itemize}

\end{document}